\documentclass{article} 
\usepackage{iclr2027_conference,times}

\usepackage{amsmath,amsfonts,bm}

\def\secref#1{section~\ref{#1}}

\def\eqref#1{equation~\ref{#1}}

\def\1{\bm{1}}

\DeclareMathAlphabet{\mathsfit}{\encodingdefault}{\sfdefault}{m}{sl}
\SetMathAlphabet{\mathsfit}{bold}{\encodingdefault}{\sfdefault}{bx}{n}

\definecolor{citeblue}{RGB}{0,148,194}
\definecolor{linkred}{RGB}{217,84,61}
\usepackage[colorlinks=true,
            citecolor=citeblue,
            linkcolor=linkred,
            urlcolor=citeblue]{hyperref}

\usepackage{url}
\usepackage{booktabs}
\usepackage{amsmath}
\usepackage{listings}
\usepackage{graphicx}
\usepackage{tikz}
\usepackage{wrapfig}
\usetikzlibrary{positioning}
\usepackage{multirow}
\usepackage{rotating}
\usepackage{bm}
\usepackage{enumitem}
\usepackage{xcolor}
\usepackage{colortbl} 
\usepackage{comment}
\definecolor{ourscolor}{HTML}{E3E1FF} 
\definecolor{seedcolor}{HTML}{F0F0F0}

\DeclareRobustCommand*\circled[1]{\tikz[baseline=(char.base)]{\node[shape=circle, draw=black, fill=white, text=black, line width=0.4pt, inner sep=0.5pt, minimum size=8.5pt,font=\sffamily\bfseries\scriptsize] (char) {#1};}}
\DeclareRobustCommand*\bcircled[1]{\tikz[baseline=(char.base)]{\node[shape=circle, fill=black, text=white, inner sep=0.5pt, minimum size=8.5pt, font=\sffamily\bfseries\scriptsize] (char) {#1};}}

\title{EvoPart: An Open, Lightweight, and Strong Hypergraph Partitioner Evolved with LLM Coder}

\author{Yugao Zhu$^{1}$, Zhicheng Guo$^{1}$, Shaobo Wang$^{2}$, Wenkai LI$^{1}$, Jing Wang$^{1}$, Yao Lu$^{1}$, Zhiyao Xie$^{1}$\thanks{Corresponding author.} \\
$^{1}$The Hong Kong University of Science and Technology \quad $^{2}$Shanghai Jiao Tong University \\
\texttt{yzhuel@connect.ust.hk, eezhiyao@ust.hk}
}

\newcommand{\revised}[1]{#1}
\iclrfinalcopy 
\begin{document}

\maketitle
\lhead{}  
\renewcommand{\headrulewidth}{0pt}  

\begin{abstract}
    Hypergraph partitioning is a fundamental NP-hard problem in VLSI physical design, scientific computing and, increasingly, LLM infrastructure. Yet the field lacks an open partitioner that is at once lightweight, strong and fast: the most influential tool, hMETIS, is closed-source, and the leading open framework, KaHyPar, spans some $27{,}000$ lines of C++, so recent work typically wraps hMETIS as a black box or replaces a single sub-step of KaHyPar. Coding agents such as AlphaEvolve and its open-source counterpart OpenEvolve offer a way forward, having already found better programs for problems including matrix multiplication. Building on OpenEvolve, we design a harness for evolving a whole solver rather than a single heuristic: it places programs in the MAP-Elites grid by behavior (running time and relative strength across $k$) rather than text, deduplicates programs by partition fingerprinting, and feeds the measured per-instance cut and wall time back into the prompt. Starting from a round-robin initial program whose cut is $97\times$ KaHyPar's, a single $200$-iteration run yields EvoPart: a lightweight and strong partitioner of $1{,}186$ lines of single-threaded C++ in one file, $22.5\times$ less code than KaHyPar. On the full ISPD98 and Titan23 benchmarks, its cut is $5.5\%$ lower than KaHyPar's in $70\%$ of KaHyPar's wall time and $5.1\%$ lower than hMETIS's \revised{at about the same wall time}, with $30$ of the $40$ instances unseen during evolution. \revised{It contains a new coarsening technique: racing two coarsenings with opposite net-size priorities inside the restarts. It also re-partitions each pair of final blocks differently from existing partitioners, by combining a V-cycle, flow refinement and a multilevel bisection from scratch.} We release the partitioner and the harness at \url{https://hkust-zhiyao.github.io/EvoPart/}.

\begin{figure}[h!]
\centering
\includegraphics[width=0.9\textwidth]{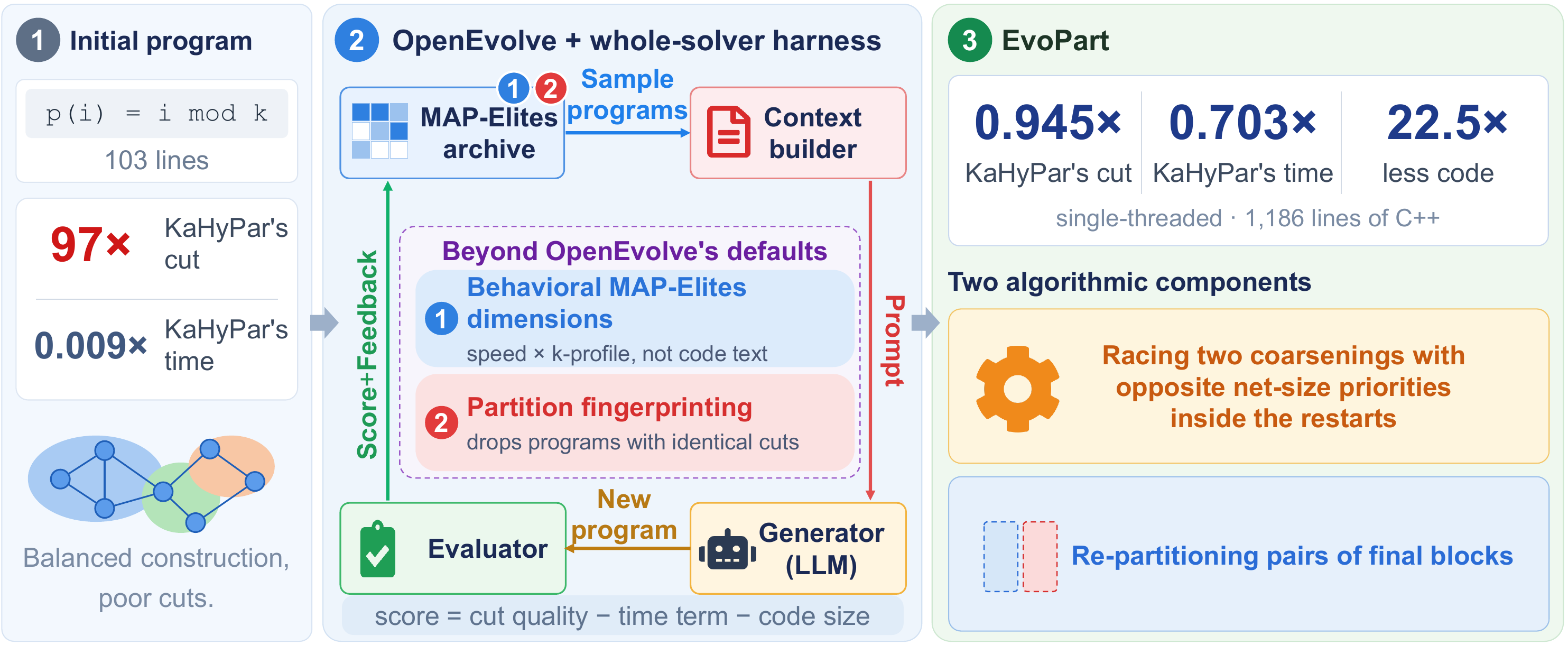}
\caption{\revised{From a round-robin initial program to a small open partitioner. \emph{Left:} the starting program assigns vertex $i$ to part $i \bmod k$ and cuts $97\times$ as many nets as KaHyPar. \emph{Middle:} LLM code evolution with OpenEvolve~\citep{openevolve} under a harness tailored to evolving a whole solver; \circled{1}--\circled{2} mark where it departs from OpenEvolve's defaults. \emph{Right:} the evolved partitioner, EvoPart, compared with KaHyPar over the full ISPD98 and Titan23 suites, and its two algorithmic components (\secref{sec:ana}).}}
\label{fig:teaser}
\vspace{-.15in}
\end{figure}

\end{abstract}

\section{Introduction}
    \label{sec:intro}

Hypergraph partitioning is a fundamental NP-hard problem: cut a system into capacity-bounded parts while keeping the communication between them as small as possible. It has a long history in VLSI physical design and scientific computing, and it now recurs throughout machine-learning infrastructure. Placing the experts of a mixture-of-experts layer across devices is itself such a problem: MoETuner~\citep{go2025moetuner} assigns experts to GPUs under load-balance constraints while minimizing the token traffic routed between them. Distributed GNN training systems such as DistDGL~\citep{zheng2020distdgl} partition the input graph with METIS~\citep{karypis1998fast} so that few edges cross machines, and \citet{demirci2022scalable} further show that partitioning with the hypergraph partitioners PaToH~\citep{ccatalyurek2011patoh} and KaHyPar~\citep{schlag2023high} yields faster distributed GCN training. Progress on the underlying problem therefore compounds across domains.

Despite its importance, the field lacks a good open foundation. The most influential partitioner, hMETIS~\citep{karypis1997multilevel}, is closed source, and several follow-up works~\citep{bustany2022specpart,bustany2023k} embed it as a black-box subroutine. The main open-source alternative, KaHyPar~\citep{schlag2023high}, has grown through years of incremental extensions into a large codebase that combines many algorithms in each phase; architecture-level changes are therefore hard, and works built on it typically only modify a single stage of the pipeline (e.g., SHyPar~\citep{sajadinia2025shypar}, IMPart~\citep{zhu2026impart}). Derived problems such as multi-FPGA system partitioning, which imposes additional physical constraints, are therefore usually addressed with multilevel frameworks implemented from scratch~\citep{zhu2026mfspart}, which lack the engineering refinements of mature partitioners such as hMETIS and KaHyPar.

\begin{wraptable}{r}{0.40\textwidth}
\vspace{-1.1\baselineskip}
\centering
\small
\setlength{\abovecaptionskip}{0pt}
\setlength{\belowcaptionskip}{4pt}
\caption{Code size, cut and wall time of EvoPart over the full ISPD98 and Titan23 suites, normalized to KaHyPar ($=1.000$); lower is better.}
\label{tab:intro-summary}
\begin{tabular}{@{}lrr@{}}
\toprule
 & KaHyPar  & EvoPart \\
\midrule
C++ lines   & $26{,}628$  & $\mathbf{1{,}186}$ \\
Cut         & $1.000$     & $\mathbf{0.945}$ \\
Wall time   & $1.000$     & $\mathbf{0.703}$ \\
\bottomrule
\end{tabular}
\vspace{-0.8\baselineskip}
\end{wraptable}

We therefore aim for an algorithm that is \emph{better} than the leading hypergraph partitioners, not merely competitive with them, while remaining fully open source and small enough for researchers to read and extend easily. KaHyPar's partitioning library and the algorithm libraries it depends on comprise $26{,}628$ lines of C++ (excluding comments and blank lines, here and throughout); our evolved partitioner, EvoPart, is only $1{,}186$ lines in one file, $22.5\times$ smaller. It is also stronger: on the union of the ISPD98~\citep{alpert1998ispd98} and Titan23~\citep{murray2013titan} benchmark suites, it achieves a $5.5\%$ lower cut than KaHyPar in $70\%$ of KaHyPar's wall time (Table~\ref{tab:intro-summary}). hMETIS, KaHyPar and EvoPart all run single-threaded. EvoPart thus offers the community a new open starting point --- and not merely a compact re-implementation of known techniques: two of its components \revised{differ from what existing partitioners do} (\secref{sec:ana}):
\begin{enumerate}[leftmargin=*]
    \item \textbf{\revised{A new coarsening technique:} Racing two coarsenings with opposite net-size priorities inside the restarts}, so that all pins of a large net, which the heavy-edge rating barely sees, can be merged into one cluster whenever that yields a better bisection.
    \item \textbf{\revised{Re-partitioning pairs of final blocks with a combination of V-cycle refinement, flow refinement and multilevel bisection from scratch}}, which can rearrange a split that the bisection tree committed to before its children existed, and thereby fine-tune the partition, one pair of blocks at a time. \revised{The step is related in idea to \citet{wang2000multi} and \citet{heuer2019network}, but differs in the operation applied to each pair.}
\end{enumerate}

The algorithm is \emph{evolved} by an LLM coding agent built on OpenEvolve~\citep{openevolve}, an open-source implementation of the AlphaEvolve~\citep{novikov2025alphaevolve} paradigm. The starting point is not a partitioner at all: an initial program of about a hundred lines that reads the hypergraph and assigns vertex $i$ to part $i \bmod k$, so that every data structure and every phase of the final program is the model's own. To evolve a whole solver rather than a single heuristic, we build a harness around OpenEvolve that departs from its defaults in two places, behavioral MAP-Elites dimensions and partition fingerprinting, and feeds the measured cut and wall time back into the prompt (\secref{sec:method}).

Our contribution is therefore two-fold:
\begin{itemize}[leftmargin=*]
\item \textbf{An open, lightweight and strong hypergraph partitioner: EvoPart.} A single-threaded, self-contained partitioner of $1{,}186$ lines in a single file whose cut is $5.5\%$ lower than KaHyPar's and $5.1\%$ lower than hMETIS's over the full ISPD98 and Titan23 suites, in $70\%$ of KaHyPar's wall time and the same wall time as hMETIS, released together with the evolution harness. \revised{Two of its components are instructive for the design of future partitioners: a new coarsening technique that races two coarsenings with opposite net-size priorities inside the restarts, and re-partitioning pairs of final blocks with a combination of techniques.}
\item \textbf{A harness for evolving a whole solver against state-of-the-art tools}, instantiated for hypergraph partitioning. It organizes the MAP-Elites grid by behavior rather than text, with speed and $k$-profile descriptors, and removes behavioral duplicates from each island with partition fingerprints; these are the two places where it departs from OpenEvolve's defaults. It feeds each program's measured cut and wall time on every training cell, together with its own printed diagnostics, back into the prompt, and ranks programs by a score that balances cut quality against running time and code length. From a round-robin initial program, a single 200-iteration run reaches a partitioner that surpasses hMETIS and KaHyPar in cut.
  \end{itemize}

\section{PRELIMINARIES}
    \label{sec:preliminaries}

\subsection{Hypergraph partitioning}
\label{sec:prelim-hgp}

A hypergraph $H=(V,E)$ generalizes a graph: each hyperedge (\emph{net}) $e \in E$ is an arbitrary subset of $V$, whose vertices are its \emph{pins}. A $k$-way partition $\Pi=\{V_1,\dots,V_k\}$ assigns each vertex to exactly one block. The goal of hypergraph partitioning is to minimize the \emph{cut-net} metric, i.e., the number of nets whose pins span more than one block, subject to a balance constraint with imbalance factor $\varepsilon$:
\begin{equation}
\label{eq:balance}
|V_p| \;\le\;  (1+\varepsilon)\Big\lceil \frac{|V|}{k} \Big\rceil 
\qquad \text{for every block } p .
\end{equation}
The problem is NP-hard, and every leading partitioner --- hMETIS~\citep{karypis1997multilevel}, PaToH~\citep{ccatalyurek2011patoh} and KaHyPar~\citep{schlag2023high} --- follows the \emph{multilevel} scheme of three phases: \emph{coarsening}, which builds a hierarchy of smaller hypergraphs by repeatedly merging tightly connected vertices; \emph{initial partitioning}, which partitions the coarsest hypergraph directly; and \emph{uncoarsening and refinement}, which projects the partition back level by level and improves it at each level with a local search such as FM~\citep{fiduccia1988linear}. A $k$-way partition is obtained either by \emph{recursive bisection} or by a \emph{direct $k$-way} method. Since coarsening and initial partitioning are randomized, a partitioner may perform several \emph{restarts}, i.e., independent multilevel runs with different random seeds, and keep the best; a finished partition can also be improved further by \emph{V-cycles}, which repeat coarsening and refinement without merging vertices of different blocks. We use this vocabulary in \secref{sec:ana} to describe the evolved program.

\subsection{LLM code evolution}
\label{sec:prelim-llm}

LLM code evolution opens a new route for combinatorial problems such as hypergraph partitioning: it replaces the hand-designed mutation operator of genetic programming with a language model. FunSearch~\citep{romera2024mathematical} pairs an LLM with a scorer and a programs database, evolving a short Python priority function inside a fixed skeleton, and produced new cap-set constructions and online bin-packing heuristics. Subsequent work refines the search. EoH~\citep{liu2024evolution} evolves a natural-language \emph{thought} alongside the code of each heuristic; ReEvo~\citep{ye2024reevo} adds LLM-written reflections on earlier generations; HSEvo~\citep{dat2025hsevo} tracks population diversity explicitly and balances it against convergence; MCTS-AHD~\citep{zheng2025monte} replaces the population with a Monte Carlo search tree; and RefineEvo~\citep{wu2026refineevo} schedules the evolutionary operators with a planner and keeps an experience pool of positive and negative lessons. All of them, however, evolve the same kind of object: one short function, such as a priority or scoring rule, while the rest of the solver stays fixed. LLaMEA~\citep{van2024llamea} and PartEvo~\citep{hu2026partition} go further and let the LLM write a complete metaheuristic, with every step producing the whole program rather than a patch.

We also start from almost nothing --- an initial program that assigns vertices round-robin --- but the partitioners that evolution produces grow to about a thousand lines of C++, and a candidate must compile and run $90$ times before it has a score. A program of that size is built up by many localized edits rather than rewritten in one piece at every step. AlphaEvolve~\citep{novikov2025alphaevolve} is designed for this regime: unlike FunSearch, it evolves entire code files in any language, applies edits as SEARCH/REPLACE diffs, keeps candidates in an island-structured MAP-Elites archive~\citep{mouret2015illuminating}, and tolerates evaluations that take hours. This design from Google DeepMind has been influential, and several open-source systems in the same family follow it~\citep{lange2026shinkaevolve,assumpccao2025codeevolve}. Since AlphaEvolve itself is closed source, we build on OpenEvolve~\citep{openevolve}, an open-source reimplementation of its design.

\section{Evolution Setup}
    \label{sec:method}

\begin{figure}[t]
\centering
\includegraphics[width=\textwidth]{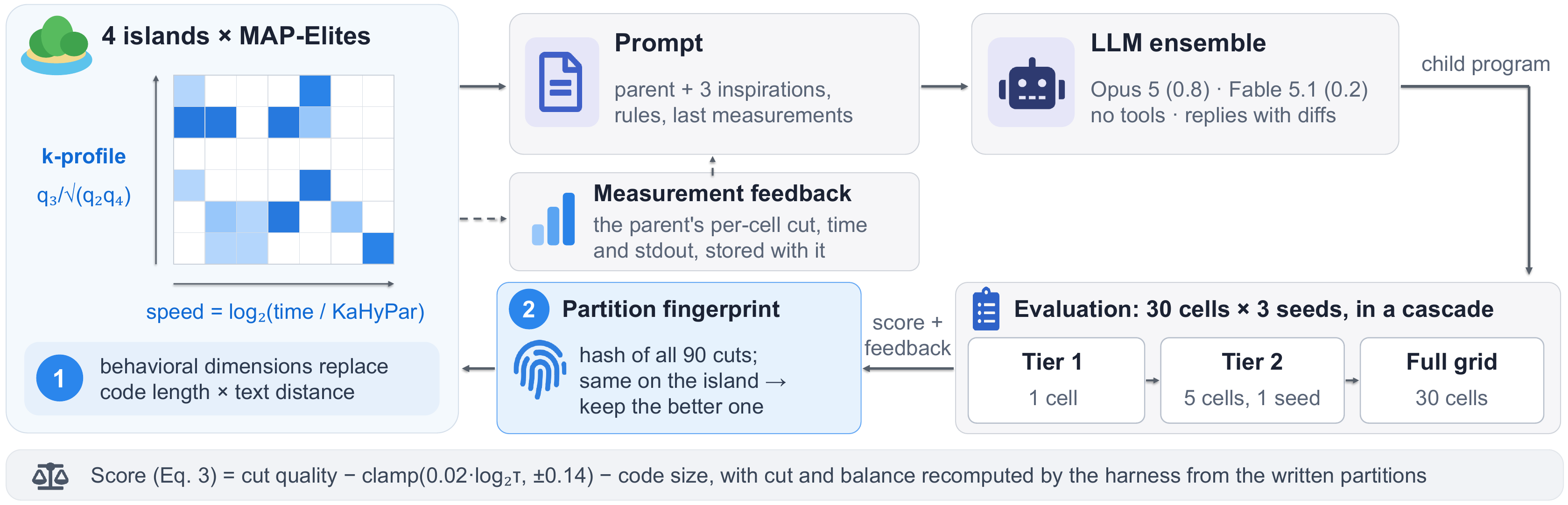}
\caption{One iteration of the evolution loop. Blue marks where we depart from OpenEvolve's defaults: \circled{1} behavioral MAP-Elites dimensions and \circled{2} partition fingerprinting in the population. The measurements of every evaluation are stored with the program and enter the prompt whenever that program is chosen as the parent.}
\label{fig:harness}
\end{figure}

We evolve the partitioner in a single run of OpenEvolve, starting from an initial program that assigns vertices round-robin. Figure~\ref{fig:harness} shows one iteration: a prompt is built around a parent drawn from the population, an LLM answers with diffs, the child is evaluated on a training grid, and its score and its two behavioral descriptors, speed and $k$-profile (\circled{1} below), decide whether and where it enters the population, while its measurements are fed back to the prompt that edits it next. We describe the parts of the loop in this order; where we depart from OpenEvolve's defaults is marked in blue in the figure and numbered \circled{1}--\circled{2} below.

\begin{itemize}[leftmargin=*]

\item \textbf{Evolved partitioner.} What the LLM edits is one C++ file, \texttt{partition.cpp}, that is the whole partitioner: parser, data structures, algorithm and output. The starting file reads the \texttt{.hgr}, assigns vertex $i$ to part $i \bmod k$ and writes the result --- balanced, but cutting nearly every net ($97\times$ KaHyPar's cut). The model edits it with SEARCH/REPLACE diffs against the text, and the evaluator recomputes cut and balance from the partition file, so the program cannot redefine the objective.\looseness=-2

\item \textbf{Prompt.} Each prompt holds four parts: a fixed system message that states the task, the training grid, the scoring rules of~\eqref{eq:score} and the rules (one file, single-threaded), but contains no code; the parent program with a short description of its algorithm, which the lineage maintains through the same diffs; the parent's measurements (see \emph{measurement feedback} below); and three inspirations, two of the best programs and one random program of the parent's island, each with its score and description. The model has no tools and cannot see the partitioners installed on our machine; a reply without a diff is discarded.

\item \textbf{Population.} Candidates are kept in an island-based MAP-Elites structure~\citep{mouret2015illuminating} --- four islands, $150$ programs, migration every $25$ generations --- from which the prompt sampler draws the parent and the inspirations for each iteration. We change two things about how a program enters and stays in it.

\begin{itemize}

\item \circled{1} \textbf{Behavioral MAP-Elites dimensions.} OpenEvolve places a program in the MAP-Elites grid by two textual features, \emph{complexity} (the character count of the source) and \emph{diversity} (a text distance to about twenty reference programs), so programs that differ only in comments, dead code or renamed variables, exactly what LLM edits keep producing, occupy different cells and are all kept. We replace both with \emph{behavioral} descriptors computed by the evaluator:
\begin{equation}
\label{eq:behavior}
\mathrm{speed} \;=\; \mathrm{clamp}\big(\log_2 \tau,\, [-2, 5]\big),
\qquad
\text{$k$-profile} \;=\; \frac{q_3}{\sqrt{q_2\, q_4}}\ \ \text{clamped to } [0.5, 2],
\end{equation}
where $\tau$ is the slowdown relative to KaHyPar and $q_k$ is the geometric mean of the cut-quality ratios $c^{\mathrm{ref}}/c$ over the cells with that $k$; each dimension has ten bins. The log scale makes $2\times$ faster and $2\times$ slower symmetric steps, and the $k$-profile, centered at $1$, compares a program's skill at a non-power-of-two $k$ with its skill at powers of two, which tends to separate recursive bisection from direct $k$-way strategies.

\item \circled{2} \textbf{Partition fingerprinting.} Programs that produce the same partitions, for instance one carrying dead code or computing the same result at a different cost, pass OpenEvolve's duplicate check, which compares source text. Each fully evaluated candidate therefore carries a fingerprint, a hash of its $90$ cut values on the training grid; equal fingerprints almost certainly mean the same algorithm. When a child's fingerprint matches a program on its island, only the one with the higher score stays, so a duplicate survives only if it improves on the resident, e.g.\ by running faster at the same cuts.

\end{itemize}

\item \textbf{LLM ensemble.} Each iteration draws its model from an ensemble of two: Claude Opus~5 with weight $0.8$ and Claude Fable~5.1 with weight $0.2$. The run lasts $200$ iterations with four candidates in flight at a time. The model sees only the prompt and answers only with diffs; the harness applies them to obtain the child program and compiles it.

\item \textbf{Evaluation.} A candidate is run single-threaded on a fixed training grid and scored only on the partition files it writes, one part id per vertex, \textbf{never on what it reports about itself}.
\label{sec:traingrid}

\begin{itemize}

\item \textbf{Training grid.} The grid must be small enough to keep evaluation fast, yet representative enough that improvements found on it generalize. It has ten instances, each at $k \in \{2,3,4\}$ with three seeds, i.e.\ $30$ cells and $90$ runs per candidate. Five come from ISPD98 (\texttt{ibm01}, \texttt{ibm05}, \texttt{ibm09}, \texttt{ibm13}, \texttt{ibm17}), evenly spaced from $13$k to $185$k vertices to cover a range of scales. Five come from Titan23, a suite with many large hyperedges (\texttt{neuron}, \texttt{cholesky\_mc}, \texttt{minres}, \texttt{openCV}, \texttt{gsm\_switch}), all of moderate size to keep evaluation fast and drawn from several application domains to represent the suite. The other $13$ ISPD98 and $17$ Titan23 instances never feed back into the evolution and are marked as held out in the appendix tables.

\item \textbf{Cross-tier reuse in the cascade.} As in OpenEvolve, a candidate passes three tiers, a single small cell, a five-cell grid with one seed, and the full grid, and moves on only if its score exceeds a threshold; every $(\text{instance}, k, \text{seed})$ result is cached, so a later tier runs only the cells not yet measured.

\item \textbf{Score.} Let $c^{\mathrm{ref}}_{i,k}$ and $t^{\mathrm{ref}}_{i,k}$ be the cut and wall time of KaHyPar~\citep{schlag2023high} on cell $(i,k)$, medians over three seeds, and let $c_{i,k}$ and $t_{i,k}$ be the candidate's medians on the same cell. With $\tau$ the geometric mean of $t_{i,k}/t^{\mathrm{ref}}_{i,k}$ over the $N$ cells, the fitness is
\begin{equation}
\label{eq:score}
\mathrm{score} =
\underbrace{\Big(\textstyle\prod_{i,k} \frac{c^{\mathrm{ref}}_{i,k}}{c_{i,k}}\Big)^{1/N}}_{\text{cut quality}}
-\underbrace{\mathrm{clamp}\big(0.02 \log_2 \tau,\ \pm 0.14\big)}_{\text{time term}}
-\underbrace{\min(10^{-8} \mathrm{chars},\, 0.003)}_{\text{code size}} .
\end{equation}
Cut quality is the main objective; running time and code size enter as small additive terms. Cut and time are dimensionless ratios to KaHyPar, time on a log scale, and the weight of $0.02$ makes a $2\times$ slowdown cost as much as $2\%$ of cut quality. \revised{KaHyPar serves only as the reference of the score: we chose it because it is the most widely used open-source single-threaded partitioner, the model never sees its code, and in principle any other partitioner could take this role.} A cell scores zero, which zeroes the whole geometric mean, if any seed fails to compile, crashes, exceeds the time limit, or writes an unreadable partition or one that violates~\eqref{eq:balance}.

\end{itemize}

\item \textbf{Measurement feedback.} Two kinds of feedback reach the prompt that edits a program next. The first is written by the evaluator: the cut and wall time of every cell against the reference, plus a per-$k$ summary of both. The second is written by the program itself: whatever a candidate prints during evaluation (via \texttt{std::cout} or \texttt{printf}), such as a per-phase timing breakdown or the strategy an internal portfolio selected, is passed on as debugging notes for its own descendants, so the evolution can develop its own diagnostics. Appendix~\ref{app:feedback} gives an example of each.

\end{itemize}

\section{Algorithm analysis}
    \label{sec:ana}
    The evolved partitioner was written from an initial program that assigned vertices round-robin; every data structure and every phase below is the model's. This section describes what the final program does and what in it is new. 

The program is a multilevel recursive-bisection partitioner of $1{,}186$ lines in one file, with the hypergraph in CSR arrays. The rest of the program follows established practice in multilevel hypergraph partitioners~\citep{karypis1997multilevel,schlag2023high,heuer2019network,ccatalyurek2011patoh}; \revised{the component marked \bcircled{1} is a new coarsening technique, and the one marked \bcircled{2} is an instructive re-partitioning step.}

\begin{itemize}[leftmargin=*]

\item \textbf{Coarsening.} Vertices are merged one at a time into the neighbouring cluster with the highest heavy-edge rating $\sum_e w(e)/(|e|-1)$, until about $200$ vertices remain; a cluster may weigh at most $1.5\times$ the average weight of a coarsest vertex, and coarse nets that have become identical are merged.
\begin{itemize}
\item \emph{Rating by net-size class.} Nets are divided into three size classes for rating: up to $16$ pins, $17$--$128$ pins, and $129$--$400$ pins; nets with more than $400$ pins are ignored. A vertex scans the classes from smallest to largest and proceeds to a larger class only if rating budget remains, so small nets, which most clearly identify a partner, are always counted.
\item \emph{Racing two coarsenings with opposite net-size priorities inside the restarts} \bcircled{1}. When nets with more than $60$ pins hold at least $12\%$ of all pins, the restarts of every bisection alternate between two coarsenings with opposite priorities and keep the better bisection. Even restarts use the heavy-edge clustering above, which favours small nets. Odd restarts, at every level, first contract whole nets of $8$ to $512$ pins, largest first, each into one cluster if none of its pins is clustered yet and the cluster fits the weight cap, until half of the vertices are used; the heavy-edge clustering then handles the remaining vertices. \revised{Contracting whole nets is known from hyperedge coarsening in hMETIS~\citep{karypis1997multilevel}, which prefers small nets, and from BiPart~\citep{maleki2021bipart}, which may merge a large net only in part. To our knowledge, both this coarsening (whole, disjoint large nets first, heavy-edge clustering for the rest) and racing it against plain clustering inside every bisection are new.}
\end{itemize}

\item \textbf{Initial partitioning.} On the coarsest graph, $3$ to $30$ partitions are grown greedily from random seed vertices, each polished by FM; the best is kept.

\item \textbf{Refinement.}
\begin{itemize}
\item \emph{Two-way FM.} The program runs FM~\citep{fiduccia1988linear} for up to $6$ passes per level, with candidate moves restricted to boundary vertices and rollback to the best prefix; nets of more than $10^4$ pins are left out of the gain updates.
\item \emph{Whole-net compound moves.} A cut net with many pins on both sides is a plateau for single-vertex FM; the program moves all pins of one side across at once when the cut decreases and the balance holds.
\item \emph{Flow refinement.} As in KaHyPar-MF~\citep{heuer2019network}, the program takes a small region around the cut at the finest level, builds a flow network on it, and finds a minimum cut with Dinic's algorithm. If the new cut violates the balance constraint, the region is halved and the step is repeated. Flow steps alternate with FM until the cut stops improving.
\end{itemize}

\item \textbf{Restarts and V-cycles.} Each bisection is run from scratch $3$ to $24$ times, stopping once $12$ (small graphs) or $5$ (large graphs) consecutive restarts fail to improve or the budget is spent. The best bisection is then refined in three steps: flow refinement, up to $8$ V-cycles (stopped after two consecutive failures), and flow refinement again.

\item \textbf{$k$ parts.}
\begin{itemize}
\item \emph{Recursive bisection.} A block that still has to be split reserves $30\%$ of its balance slack for the bisections below it.  For $k\ge3$ the whole recursion is run twice with different seeds and the result with the lower $k$-way cut is kept.

\item \emph{Re-partitioning pairs of final blocks} \bcircled{2}. \revised{\citet{wang2000multi} re-bisect pairs of blocks from scratch with hMETIS, and KaHyPar and Mt-KaHyPar refine pairs with flows in a region around the cut~\citep{heuer2019network}. EvoPart re-partitions each pair of final blocks with a combination of techniques: it first improves the current split with a V-cycle that never merges vertices of different blocks, followed by flow refinement, and, when the time budget allows, it also bisects the pair from scratch. The result replaces the pair whenever it lowers the cut. One pass over all pairs is a pair sweep; at most three sweeps are run, as long as each still lowers the cut.}
\end{itemize}

\item \textbf{Instance-adaptive budget.} \revised{Before partitioning, the program estimates KaHyPar's running time on the instance as $t_K = p\sqrt{k/2}\,(10^{-5} + 3.2\cdot 10^{-4}\beta)$ seconds, where $p$ is the number of pins and $\beta$ the share of pins in nets with more than 60 pins, and sets its own wall-clock target to $T = 0.22\,t_K$, clamped to $[1.2, 240]$ seconds. The minimum number of restarts per bisection always runs, so the actual time can exceed $T$; $T$ only limits the further restarts and V-cycles. The formula and its constants were written by the model under the time term of Equation~\ref{eq:score}, so EvoPart's running time is tied to KaHyPar's by construction.}

\end{itemize}

\begin{figure}[t]
\centering
\includegraphics[width=\textwidth]{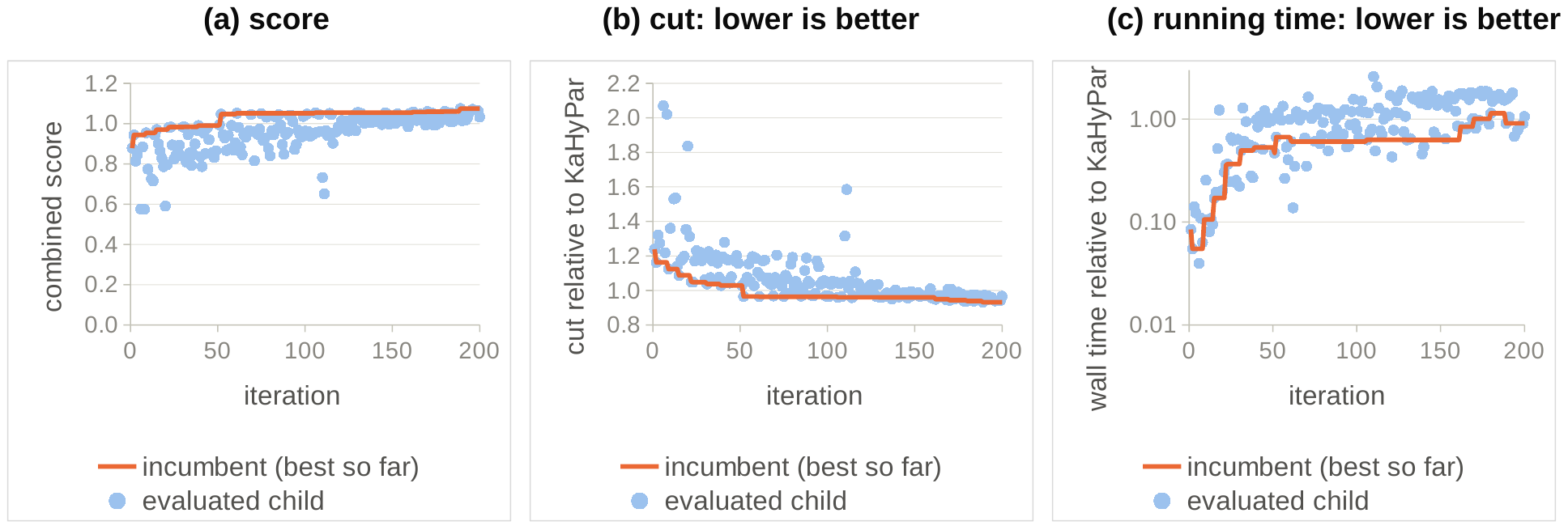}
\caption{The evolution run. Each dot is one evaluated child, the line is the incumbent: (a)~score, (b)~cut relative to KaHyPar (the geometric mean of our cut over KaHyPar's on the training grid), (c)~wall time relative to KaHyPar (log scale). Children that failed to compile or produced an infeasible partition score zero and are omitted.}
\label{fig:traj}
\vspace{-.15in}
\end{figure}

\revised{The two components are worth carrying into hand-written partitioners. Racing two coarsenings with opposite net-size priorities \bcircled{1} targets large nets, which the heavy-edge rating barely sees and single-vertex FM cannot repair once they are split. On instances with many such nets, open frameworks such as KaHyPar and Mt-KaHyPar trade cut quality against running time (Table~\ref{tab:titan}). Rather than deciding per instance which nets to merge first, the restarts try both priorities and keep the better bisection, which lowers the cut at no extra running time (Figure~\ref{fig:ablation}(a,\,b)). We see this as a promising direction for handling large nets. Re-partitioning pairs of final blocks \bcircled{2} combines a V-cycle, flow refinement and a bisection from scratch, and reaches a lower cut than either existing pairwise operation alone, i.e., bisection from scratch~\citep{wang2000multi} or flow refinement~\citep{heuer2019network} (Figure~\ref{fig:ablation}(c,\,d)).}

\section{Experiments}
    \label{sec:exp}
    \subsection{Setup}
\label{sec:setup-exp}

We evaluate on the two standard benchmarks, ISPD98~\citep{alpert1998ispd98} ($18$ instances) and Titan23~\citep{murray2013titan} ($22$ instances), whose instance sizes are listed in Appendix~\ref{app:datasets}, with $k \in \{2,3,4\}$, imbalance $\varepsilon = 0.02$, and three seeds per $(\text{instance},k)$ cell --- $360$ partitioner runs per system. We report the average and the best of the three seeds, and the average wall time. \revised{The reference is KaHyPar~\citep{schlag2023high} with its quality configuration \texttt{cut\_kKaHyPar\_sea20.ini}, the configuration its authors recommend for the cut objective. The other baselines are hMETIS~\citep{karypis1997multilevel} 2.0pre1, Mt-KaHyPar~\citep{gottesburen2024scalable} (highest-quality preset), PaToH~\citep{ccatalyurek2011patoh} (quality preset) and K-SpecPart~\citep{bustany2023k}. All systems run single-threaded on the same machine (Mt-KaHyPar and K-SpecPart with their thread counts set to $1$).}

\subsection{Comparison with \revised{existing partitioners}}
\label{sec:exp-main}

\textbf{The evolution run.} The evolution ran for $200$ iterations. Figure~\ref{fig:traj} shows the score, the cut and the wall time of every evaluated child against the iteration, together with the incumbent (the best program so far). The first child already turned the initial program into a working multilevel partitioner, with a cut of $1.24\times$ KaHyPar's in $8\%$ of KaHyPar's time. The highest score of the run was reached at iteration~$189$, with a cut of $0.93\times$ KaHyPar's and a wall time of $0.91\times$ KaHyPar's \emph{on the training grid}. We take this program as EvoPart; it is selected on training-grid measurements only and is a single file of $1{,}186$ lines of C++.

\begin{table}[!t]
\vspace{-.1in}
\caption{\revised{ISPD98 ($18$ instances, $k\in\{2,3,4\}$, $3$ seeds): cut size and wall time normalized to KaHyPar ($=1.00$), geometric means of per-instance ratios; lower is better. \emph{Avg} is the mean over the three seeds, \emph{Best} the best of the three, \emph{Time} the mean wall time. The best value in each column is in bold.} }
\label{tab:main}
\centering
\small
\setlength{\tabcolsep}{5pt}
\renewcommand{\arraystretch}{1.2}
\setlength{\aboverulesep}{0pt}
\setlength{\belowrulesep}{0pt}
\begin{tabular}{l|ccc|ccc|ccc}
\toprule
\multirow{2}{*}{\textbf{System}}
  & \multicolumn{3}{c|}{$\bm{k=2}$}
  & \multicolumn{3}{c|}{$\bm{k=3}$}
  & \multicolumn{3}{c}{$\bm{k=4}$} \\
\cmidrule(lr){2-4}\cmidrule(lr){5-7}\cmidrule(lr){8-10}
  & \textbf{Avg} & \textbf{Best} & \textbf{Time}
  & \textbf{Avg} & \textbf{Best} & \textbf{Time}
  & \textbf{Avg} & \textbf{Best} & \textbf{Time} \\
\midrule
KaHyPar & 1.000 & 1.000 & 1.00
        & 1.000 & 1.000 & 1.00
        & 1.000 & 1.000 & 1.00 \\
hMETIS  & 0.994 & 1.007 & 2.33
        & 1.005 & 1.020 & 1.95
        & 0.993 & 1.005 & 1.85 \\
Mt-KaHyPar& 1.004 & 0.993 & 1.05
        & 1.024 & 1.021 & 1.11
        & 1.007 & 1.006 & 1.08 \\
PaToH   & 1.037 & 1.015 & \textbf{0.38}
        & 1.090 & 1.072 & \textbf{0.40}
        & 1.068 & 1.061 & \textbf{0.41} \\
K-SpecPart& \textbf{0.978} & \textbf{0.983} & 46.5
        & \textbf{0.984} & \textbf{0.996} & 32.7
        & \textbf{0.979} & \textbf{0.992} & 35.0 \\
\midrule
\rowcolor{ourscolor}
EvoPart & 0.992 & 0.993 & 0.88
        & 0.999 & 1.008 & 2.93
        & 0.986 & 0.998 & 2.94 \\
\bottomrule
\end{tabular}
\vspace{-.2in}
\end{table}

\begin{table}[!t]
\caption{\revised{Titan23 ($22$ instances, $k\in\{2,3,4\}$, $3$ seeds), in the format of Table~\ref{tab:main}; KaHyPar $=1.00$, lower is better throughout.} }
\label{tab:titan}
\centering
\small
\setlength{\tabcolsep}{5pt}
\renewcommand{\arraystretch}{1.2}
\setlength{\aboverulesep}{0pt}
\setlength{\belowrulesep}{0pt}
\begin{tabular}{l|ccc|ccc|ccc}
\toprule
\multirow{2}{*}{\textbf{System}}
  & \multicolumn{3}{c|}{$\bm{k=2}$}
  & \multicolumn{3}{c|}{$\bm{k=3}$}
  & \multicolumn{3}{c}{$\bm{k=4}$} \\
\cmidrule(lr){2-4}\cmidrule(lr){5-7}\cmidrule(lr){8-10}
  & \textbf{Avg} & \textbf{Best} & \textbf{Time}
  & \textbf{Avg} & \textbf{Best} & \textbf{Time}
  & \textbf{Avg} & \textbf{Best} & \textbf{Time} \\
\midrule
KaHyPar & 1.000 & 1.000 & 1.00
        & 1.000 & 1.000 & 1.00
        & 1.000 & 1.000 & 1.00 \\
hMETIS  & 1.005 & 1.013 & 0.38
        & 0.967 & 1.007 & 0.27
        & 1.015 & 1.023 & 0.22 \\
Mt-KaHyPar& 1.084 & 1.022 & 0.24
        & 1.060 & 1.049 & 0.19
        & 1.043 & 1.022 & 0.16 \\
PaToH   & 1.011 & 1.006 & \textbf{0.07}
        & 0.977 & 1.012 & \textbf{0.07}
        & 1.029 & 1.024 & \textbf{0.07} \\
K-SpecPart& \textbf{0.917} & \textbf{0.942} & 5.73
        & 0.930 & 0.959 & 5.01
        & 0.956 & 0.955 & 5.80 \\
\midrule
\rowcolor{ourscolor}
EvoPart & 0.945 & 0.968 & 0.13
        & \textbf{0.866} & \textbf{0.909} & 0.48
        & \textbf{0.915} & \textbf{0.929} & 0.45 \\
\bottomrule
\end{tabular}
\vspace{-.05in}
\end{table}

\begin{table}[t]
\caption{\revised{Best cut at equal wall time on ISPD98 and Titan23 ($\varepsilon=0.02$), normalized to KaHyPar ($=1.000$), geometric means of per-instance ratios; lower is better. Each system is run with a number of seeds such that all systems spend about the same total time, that of one run of K-SpecPart, and the best cut over these seeds is reported; the reference is KaHyPar's best over its own seeds.}}
\label{tab:eqtime}
\centering
\small
\setlength{\tabcolsep}{6pt}
\renewcommand{\arraystretch}{1.2}
\setlength{\aboverulesep}{0pt}
\setlength{\belowrulesep}{0pt}
\begin{tabular}{l|ccc|ccc}
\toprule
\multirow{2}{*}{\textbf{System}}
  & \multicolumn{3}{c|}{\textbf{ISPD98}}
  & \multicolumn{3}{c}{\textbf{Titan23}} \\
\cmidrule(lr){2-4}\cmidrule(lr){5-7}
  & $\bm{k=2}$ & $\bm{k=3}$ & $\bm{k=4}$
  & $\bm{k=2}$ & $\bm{k=3}$ & $\bm{k=4}$ \\
\midrule
KaHyPar    & \textbf{1.000} & 1.000 & 1.000 & 1.000 & 1.000 & 1.000 \\
hMETIS     & 1.010 & 0.998 & 0.991 & 0.953 & 0.978 & 1.005 \\
Mt-KaHyPar & 1.001 & \textbf{0.981} & 1.060 & 0.943 & 0.940 & 0.999 \\
PaToH      & 1.006 & 1.039 & 0.997 & 0.935 & 0.959 & 0.970 \\
K-SpecPart & 1.009 & 1.016 & 1.005 & 1.015 & 1.032 & 1.056 \\
\midrule
\rowcolor{ourscolor}
EvoPart    & \textbf{1.000} & 0.994 & \textbf{0.971} & \textbf{0.930} & \textbf{0.895} & \textbf{0.936} \\
\bottomrule
\end{tabular}
\end{table}


\revised{\textbf{ISPD98.} On ISPD98 (Table~\ref{tab:main}) the multilevel partitioners are close. Among them (hMETIS, KaHyPar, Mt-KaHyPar and PaToH), ours has the lowest average cut at every $k$ ($0.992$, $0.999$ and $0.986\times$ KaHyPar's), and its best-of-three cut matches KaHyPar's. K-SpecPart reaches a $0.7$--$1.5\%$ lower cut than ours, at $33$--$47\times$ KaHyPar's time. In running time, ours is faster than every system except PaToH at $k{=}2$ ($0.88\times$ KaHyPar's time) and slower at $k{=}3$ and $4$ ($2.9\times$ KaHyPar), where the program spends its budget on two runs of the whole recursion with different seeds, followed by re-partitioning the final blocks pair by pair; PaToH is the fastest system throughout, at a $4$--$9\%$ higher cut than KaHyPar. At equal wall time (Table~\ref{tab:eqtime}), ours has the lowest cut at $k{=}4$, ties with KaHyPar at $k{=}2$, and is second to Mt-KaHyPar at $k{=}3$.}

\begin{figure}[!t]
\centering
\includegraphics[width=0.95\textwidth]{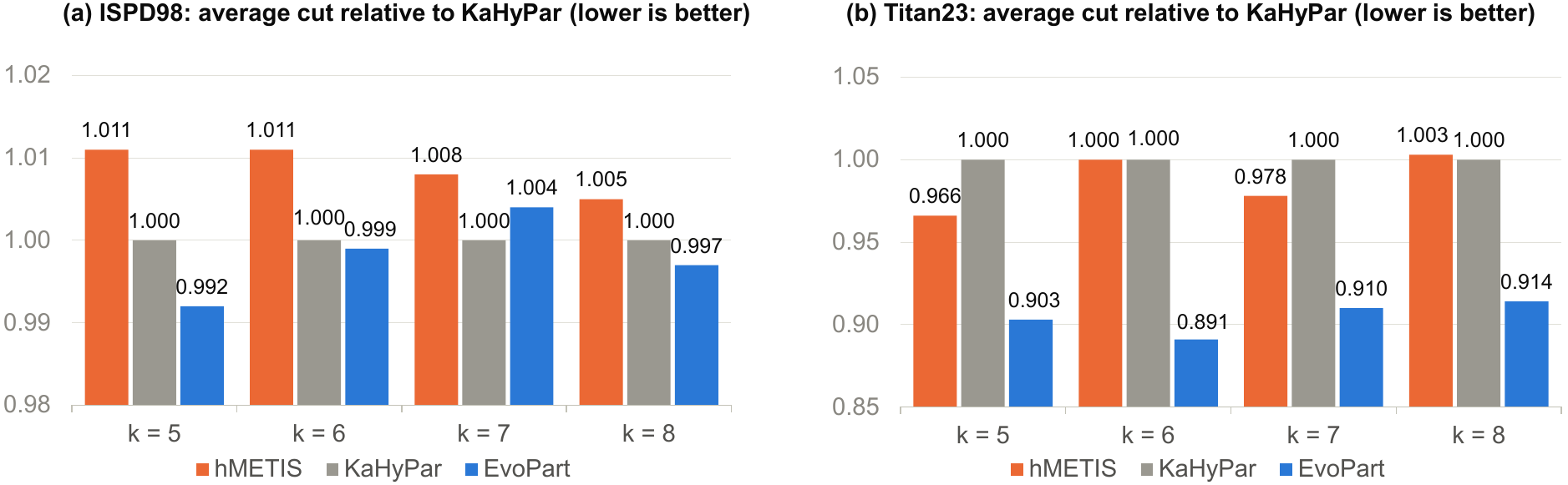}
\vspace{-.2in}
\caption{Average cut over three seeds at $k \in \{5,6,7,8\}$ relative to KaHyPar, on (a)~ISPD98 and (b)~Titan23. The evolution only ever evaluated $k \in \{2,3,4\}$.}
\label{fig:k58}
\vspace{-.2in}
\end{figure}


\revised{\textbf{Titan23.} The picture on Titan23 (Table~\ref{tab:titan}) is where the evolved program separates from the multilevel baselines. Its cut is $0.908\times$ KaHyPar's over the suite and $0.866\times$ at $k{=}3$, in $0.30\times$ KaHyPar's wall time. hMETIS is comparable to ours in running time on this suite but matches KaHyPar's cut only within $0.5\%$, so ours is $8.8\%$ better in cut than hMETIS. K-SpecPart has a $3.0\%$ lower cut than ours at $k{=}2$ but a $4$--$7\%$ higher cut at $k{=}3$ and $4$, at more than ten times our running time. At equal wall time (Table~\ref{tab:eqtime}), ours has the lowest cut at every $k$. The running times on this suite reflect how each system treats large nets. KaHyPar removes only nets above $50{,}000$ pins, so all other large nets take part in its coarsening and in its $n$-level FM, which makes it slow on Titan23. Mt-KaHyPar ignores large nets in its coarsening rating and refinement; it needs only $0.16$--$0.24\times$ KaHyPar's time, at a $4$--$8\%$ higher cut, although at equal wall time it is ahead of KaHyPar. EvoPart's race between two coarsenings with opposite net-size priorities (\secref{sec:ana}), which triggers only where large nets hold a real share of the pins, addresses this weakness: it reaches a lower cut than both in $0.13$--$0.48\times$ KaHyPar's time (Figure~\ref{fig:ablation}(a,\,b)). Re-partitioning pairs of final blocks with a combination of techniques also pays off on this suite (Figure~\ref{fig:ablation}(c,\,d).}

\begin{figure}[!t]
\centering
\includegraphics[width=0.85\textwidth]{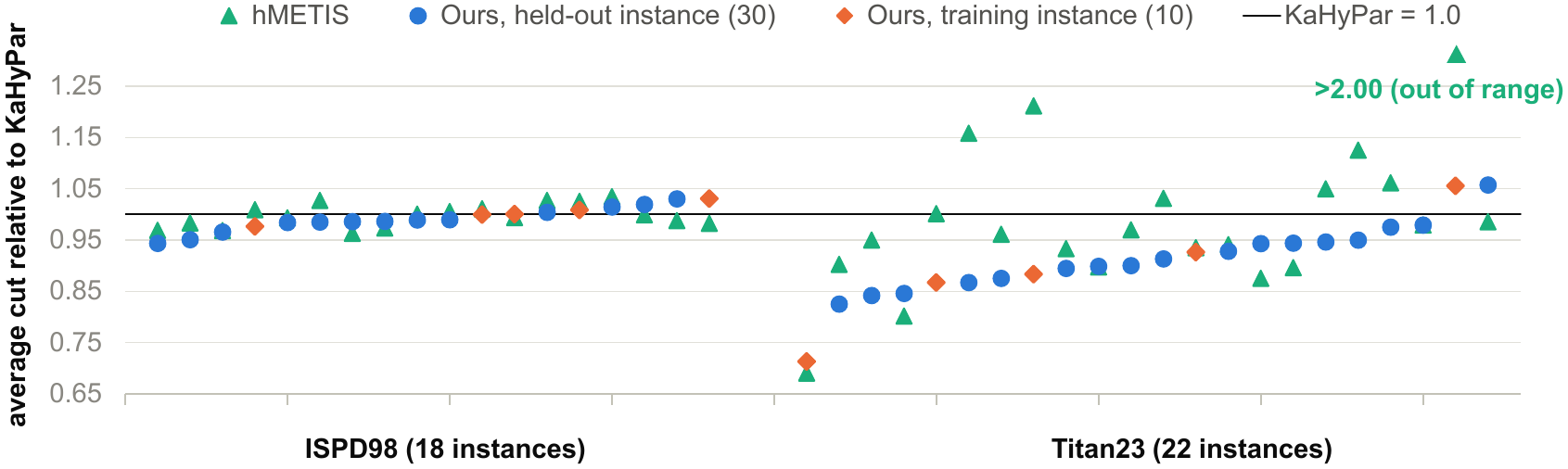}
\caption{Average cut of EvoPart and hMETIS relative to KaHyPar on each of the $40$ instances (geometric mean over $k\in\{2,3,4\}$, average of three seeds), sorted within each suite by EvoPart's ratio; values below $1$ are better than KaHyPar. hMETIS's $2.00\times$ on \texttt{gsm\_switch} is off the scale. \revised{The other baselines are compared in Tables~\ref{tab:main}, \ref{tab:titan} and \ref{tab:eqtime}.}}
\label{fig:perinst}
\vspace{-.2in}
\end{figure}

\textbf{Whole benchmark.} Over the whole benchmark the evolved partitioner's cut is $5.5\%$ lower than KaHyPar's and $5.1\%$ lower than hMETIS's, in $70\%$ of KaHyPar's wall time and the same wall time as hMETIS. Per instance, it beats KaHyPar on $31$ of the $40$ instances and hMETIS on $27$ (Figure~\ref{fig:perinst}). On the $30$ instances never seen during evolution, its cut is $5.4\%$ lower than KaHyPar's, nearly the same as on the whole benchmark.

\textbf{Generalization to larger $k$.} To test whether EvoPart generalizes beyond the values of $k$ seen during evolution ($2$, $3$ and $4$), we also run the three systems at $k \in \{5,6,7,8\}$ on the full benchmark, again with three seeds (Figure~\ref{fig:k58}; best-of-three cuts in Appendix~\ref{app:k58}), \revised{against KaHyPar, the reference of the evolution, and hMETIS.} On ISPD98 EvoPart's average cut stays within $1\%$ of KaHyPar's at every $k$, lower at $k=5,6,8$ and slightly higher at $k=7$, and below hMETIS's throughout. On Titan23 it is $9$--$11\%$ below KaHyPar's and $6$--$11\%$ below hMETIS's, whereas hMETIS and KaHyPar are within $4\%$ of each other. EvoPart thus generalizes well across $k$.

\revised{\textbf{Further results.} Appendices~E, F and~G report the connectivity metric, results at a looser imbalance ($\varepsilon = 0.2$), and the cost and repeatability of the evolution.}

\subsection{Ablations}
\label{sec:ablation}
\vspace{-.05in}

\begin{wraptable}{r}{0.42\textwidth}
\vspace{-2.1\baselineskip}
\centering
\small
\setlength{\tabcolsep}{3pt}
\renewcommand{\arraystretch}{1.2}
\setlength{\aboverulesep}{0pt}
\setlength{\belowrulesep}{0pt}
\caption{Harness ablation: the best-score program of each run, relative to KaHyPar as in Table~\ref{tab:main}; lower is better. Textual: OpenEvolve's default descriptors.}
\label{tab:ablation-harness}
\begin{tabular}{l|cc|cc|c}
\toprule
\multirow{2}{*}{\textbf{Run}}
  & \multicolumn{2}{c|}{\textbf{ISPD98}}
  & \multicolumn{2}{c|}{\textbf{Titan23}}
  & \multirow{2}{*}{\textbf{Time}} \\
\cmidrule(lr){2-3}\cmidrule(lr){4-5}
  & \textbf{Avg} & \textbf{Best} & \textbf{Avg} & \textbf{Best} & \\
\midrule
Textual 1 & 1.002 & 1.010 & 0.935 & 0.951 & 0.81 \\
Textual 2 & 1.023 & 1.025 & 0.959 & 0.970 & \textbf{0.65} \\
Textual 3 & 1.003 & 1.013 & 0.948 & 0.965 & 1.15 \\
\midrule
\rowcolor{ourscolor}
EvoPart   & \textbf{0.992} & \textbf{\revised{0.999}} & \textbf{0.908} & \textbf{0.935} & 0.70 \\
\bottomrule
\end{tabular}
\vspace{-0.8\baselineskip}
\end{wraptable}

\textbf{Harness.} To test the behavioral MAP-Elites dimensions, we rerun the evolution three times with OpenEvolve's default textual descriptors, complexity and diversity, keeping everything else unchanged, and select from each run the program with the highest score, as for EvoPart. Table~\ref{tab:ablation-harness} evaluates the four programs on the full benchmark. All three textual runs fall short of EvoPart on both suites: their average cut is $1$--$3\%$ higher on ISPD98, where none of them beats KaHyPar, and $3$--$6\%$ higher on Titan23, at wall times of $0.65$--$1.15\times$ KaHyPar's against EvoPart's $0.70\times$. Although EvoPart comes from a single run, it leads all three textual runs on both ISPD98 and Titan23.

\begin{figure}[t]
\centering
\vspace{-.05in}
\includegraphics[width=\textwidth]{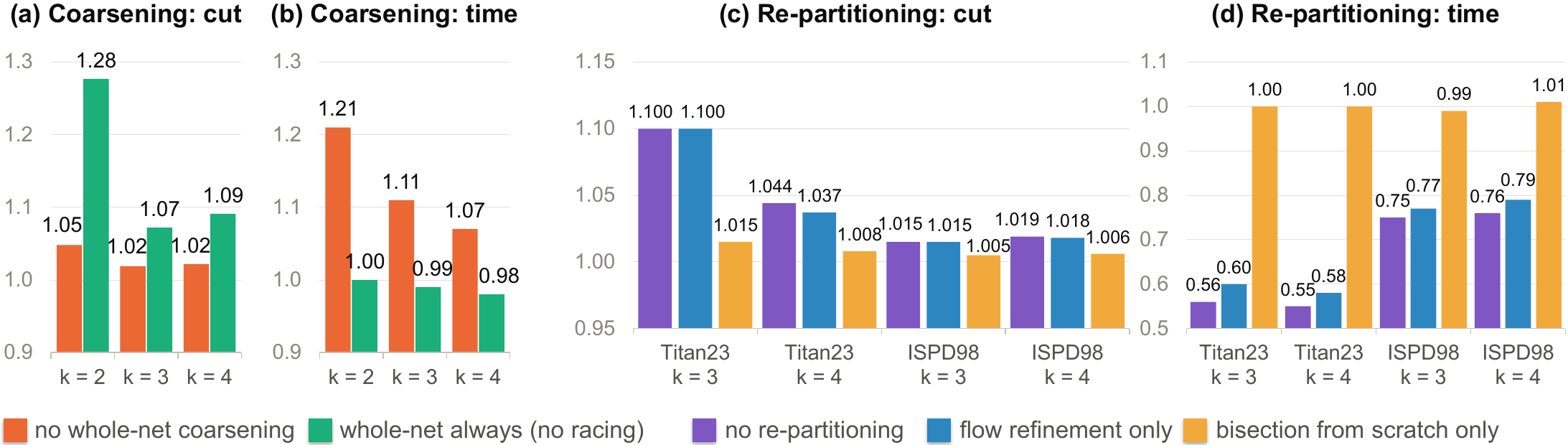}
\vspace{-.25in}
\caption{\revised{Component ablation, relative to EvoPart ($=1.00$). (a),~(b): average cut and wall time of the coarsening variants on the $21$ Titan23 instances that trigger whole-net coarsening. (c),~(d): average cut and wall time of the re-partitioning variants at $k\in\{3,4\}$ on Titan23 and ISPD98.}}
\label{fig:ablation}
\vspace{-.2in}
\end{figure}

\revised{\textbf{Coarsening.} Figure~\ref{fig:ablation}(a,\,b) compares the race between the two coarsenings with two variants, each a one-line change: \emph{no whole-net coarsening} makes every restart use only the pairwise heavy-edge clustering with rating $\sum_e w(e)/(|e|-1)$, and \emph{whole-net coarsening always} makes every restart first contract large nets whole and then apply heavy-edge clustering to the remaining vertices. Racing the two coarsenings gives a lower cut than either variant, which raise it by $3\%$ (no whole-net coarsening) or $14\%$ (whole-net coarsening always), and is no slower than either. The race is enabled on Titan23 only and leaves ISPD98 unchanged.}

\revised{\textbf{Re-partitioning.} Figure~\ref{fig:ablation}(c,\,d) compares the full step with three variants at $k \in \{3,4\}$, where it is active: \emph{no re-partitioning} removes the step, \emph{flow refinement only} keeps only the flow refinement of each pair, as in KaHyPar and Mt-KaHyPar~\citep{heuer2019network}, and \emph{bisection from scratch only} keeps only the multilevel bisection of each pair, as in \citet{wang2000multi}; for a fair comparison, we give the latter the same time budget as the full step. Compared with no re-partitioning, the full step trades time for cut: it multiplies the running time by $1.8$ on Titan23 and $1.3$ on ISPD98, and lowers the cut by $4$--$9\%$ and $1.5$--$1.9\%$, respectively. Flow refinement alone recovers almost none of this gain. Bisection from scratch alone recovers most of it, at the running time of the full step; combining it with the V-cycle and flow refinement from the current split lowers the cut by a further $0.5$--$1.5\%$ at no extra time. \citet{wang2000multi} report a gain of $1.1$--$1.3\%$ from re-bisecting pairs of blocks after recursive bisection, close to our figure on ISPD98; the gain on Titan23 is several times larger. }


\section{Conclusion}
    \label{sec:con}
    We have used an LLM coding agent built on OpenEvolve, with a harness tailored to evolving a whole solver, to evolve EvoPart, an open, lightweight and strong hypergraph partitioner. Its cut is better than or on par with that of hMETIS and KaHyPar at $k \in \{2,3,4\}$, the values it was evolved on, and also at the unseen $k \in \{5,\dots,8\}$, in about $70\%$ of KaHyPar's wall time and with $22.5\times$ less code. \revised{Two of its components, racing two coarsenings with opposite net-size priorities inside the restarts and re-partitioning pairs of final blocks with a combination of techniques, are worth carrying into hand-written partitioners.} We release EvoPart and the harness as a new starting point for open hypergraph partitioning.

\clearpage

\section*{AI use statement}
In this work, we used generative AI tools to assist with translation and method implementation. We have not used generative AI tools to develop theoretical models or conceptual frameworks, to propose or refine hypotheses, to design or provide feedback on our research methodology or experiments, to clean and reformat datasets, or to interpret results; the remaining required disclosure tasks---generating synthetic data sets, formulating mathematical claims, providing critical ingredients for proving mathematical claims, assisting in the writing of proofs, and supporting qualitative and thematic data analysis---are not applicable to this work. Additionally, we used generative AI tools to identify relevant literature, to edit the manuscript for readability, and to format tables. We have reviewed all AI-assisted work: all AI-assisted code was read, tested, and verified for correctness by the authors, and every reported number was produced by running the final code on the benchmarks described in the paper. We note that LLM-generated code is also an intrinsic component of our proposed method rather than an authoring aid (our framework performs evolutionary search directly over program code, with an LLM generating candidate programs); this is described in detail in the main text. We take responsibility for the final content of this work, including text, claims or artifacts produced with the aid of generative AI.

\section*{Reproducibility Statement}
To ensure the reproducibility of our findings, we release both our evolutionary search framework and the final evolved hypergraph partitioner as source code at the following URL: \url{https://github.com/hkust-zhiyao/EvoPart}. We believe this allows our reported results to be verified and provides a useful resource for future research on hypergraph partitioning algorithms.

\section*{Acknowledgments}
This work is supported by Hong Kong Research Grants Council (RGC) CRF-YCRG C6003-24Y, 16200724, and T46-415/25-R. It was partially conducted by ACCESS – AI Chip Center for Emerging Smart Systems, supported by the InnoHK initiative of the Innovation and Technology Commission of the Hong Kong Special Administrative Region Government.

\bibliography{iclr2027_conference}

@article{go2025moetuner,
  title={Moetuner: Optimized mixture of expert serving with balanced expert placement and token routing},
  author={Go, Seokjin and Mahajan, Divya},
  journal={arXiv preprint arXiv:2502.06643},
  year={2025}
}

@inproceedings{bustany2022specpart,
  title={SpecPart: A supervised spectral framework for hypergraph partitioning solution improvement},
  author={Bustany, Ismail and Kahng, Andrew B and Koutis, Ioannis and Pramanik, Bodhisatta and Wang, Zhiang},
  booktitle={Proceedings of the 41st IEEE/ACM International Conference on Computer-Aided Design},
  pages={1--9},
  year={2022}
}

@article{zhu2026impart,
  title={IMPart: Integration of Memetic Operations into Multi-Level Framework for Large-k-Way Hypergraph Partitioning},
  author={Zhu, Yugao and Guo, Zhicheng and Liu, Shang and Li, Mengming and Wang, Jing and Xie, Zhiyao},
  journal={arXiv preprint arXiv:2606.18117},
  year={2026}
}

@inproceedings{karypis1997multilevel,
  title={Multilevel hypergraph partitioning: Application in VLSI domain},
  author={Karypis, George and Aggarwal, Rajat and Kumar, Vipin and Shekhar, Shashi},
  booktitle={Proceedings of the 34th annual Design Automation Conference},
  pages={526--529},
  year={1997}
}

@article{schlag2023high,
  title={High-quality hypergraph partitioning},
  author={Schlag, Sebastian and Heuer, Tobias and Gottesb{\"u}ren, Lars and Akhremtsev, Yaroslav and Schulz, Christian and Sanders, Peter},
  journal={ACM Journal of Experimental Algorithmics},
  volume={27},
  pages={1--39},
  year={2023},
  publisher={ACM New York, NY}
}

@misc{openevolve,
  title = {OpenEvolve: an open-source evolutionary coding agent},
  author = {Asankhaya Sharma},
  year = {2025},
  publisher = {GitHub},
  url = {https://github.com/algorithmicsuperintelligence/openevolve}
}

@article{novikov2025alphaevolve,
  title={Alphaevolve: A coding agent for scientific and algorithmic discovery},
  author={Novikov, Alexander and V{\~u}, Ng{\^a}n and Eisenberger, Marvin and Dupont, Emilien and Huang, Po-Sen and Wagner, Adam Zsolt and Shirobokov, Sergey and Kozlovskii, Borislav and Ruiz, Francisco JR and Mehrabian, Abbas and others},
  journal={arXiv preprint arXiv:2506.13131},
  year={2025}
}

@article{romera2024mathematical,
  title={Mathematical discoveries from program search with large language models},
  author={Romera-Paredes, Bernardino and Barekatain, Mohammadamin and Novikov, Alexander and Balog, Matej and Kumar, M Pawan and Dupont, Emilien and Ruiz, Francisco JR and Ellenberg, Jordan S and Wang, Pengming and Fawzi, Omar and others},
  journal={Nature},
  volume={625},
  number={7995},
  pages={468--475},
  year={2024},
  publisher={Nature Publishing Group UK London}
}

@misc{ccatalyurek2011patoh,
  title={PaToH (Partitioning Tool for Hypergraphs).},
  author={{\c{C}}ataly{\"u}rek, {\"U}mit V and Aykanat, Cevdet},
  year={2011}
}

@article{mouret2015illuminating,
  title={Illuminating search spaces by mapping elites},
  author={Mouret, Jean-Baptiste and Clune, Jeff},
  journal={arXiv preprint arXiv:1504.04909},
  year={2015}
}

@article{liu2024evolution,
  title={Evolution of heuristics: Towards efficient automatic algorithm design using large language model},
  author={Liu, Fei and Tong, Xialiang and Yuan, Mingxuan and Lin, Xi and Luo, Fu and Wang, Zhenkun and Lu, Zhichao and Zhang, Qingfu},
  journal={arXiv preprint arXiv:2401.02051},
  year={2024}
}

@article{zheng2025monte,
  title={Monte carlo tree search for comprehensive exploration in llm-based automatic heuristic design},
  author={Zheng, Zhi and Xie, Zhuoliang and Wang, Zhenkun and Hooi, Bryan},
  journal={arXiv preprint arXiv:2501.08603},
  year={2025}
}

@article{hu2026partition,
  title={Partition to evolve: Niching-enhanced evolution with llms for automated algorithm discovery},
  author={Hu, Qinglong and Zhang, Qingfu},
  journal={Advances in Neural Information Processing Systems},
  volume={38},
  pages={154771--154817},
  year={2026}
}

@article{wu2026refineevo,
  title={RefineEvo: Planning-Guided Heuristic Evolution with Bidirectional Experience},
  author={Wu, Yang and Pan, Junran and Zhang, Yifan and Xu, Ning and Zeng, Fanshuo and Cheng, Jian},
  journal={arXiv preprint arXiv:2607.11358},
  year={2026}
}

@inproceedings{dat2025hsevo,
  title={Hsevo: Elevating automatic heuristic design with diversity-driven harmony search and genetic algorithm using llms},
  author={Dat, Pham Vu Tuan and Doan, Long and Binh, Huynh Thi Thanh},
  booktitle={Proceedings of the AAAI Conference on Artificial Intelligence},
  volume={39},
  number={25},
  pages={26931--26938},
  year={2025}
}

@article{ye2024reevo,
  title={Reevo: Large language models as hyper-heuristics with reflective evolution},
  author={Ye, Haoran and Wang, Jiarui and Cao, Zhiguang and Berto, Federico and Hua, Chuanbo and Kim, Haeyeon and Park, Jinkyoo and Song, Guojie},
  journal={Advances in neural information processing systems},
  volume={37},
  pages={43571--43608},
  year={2024}
}

@inproceedings{alpert1998ispd98,
  title={The ISPD98 circuit benchmark suite},
  author={Alpert, Charles J},
  booktitle={Proceedings of the 1998 international symposium on Physical design},
  pages={80--85},
  year={1998}
}

@inproceedings{murray2013titan,
  title={Titan: Enabling large and complex benchmarks in academic cad},
  author={Murray, Kevin E and Whitty, Scott and Liu, Suya and Luu, Jason and Betz, Vaughn},
  booktitle={2013 23rd International Conference on Field programmable Logic and Applications},
  pages={1--8},
  year={2013},
  organization={IEEE}
}

@inproceedings{zheng2020distdgl,
  title={DistDGL: Distributed graph neural network training for billion-scale graphs},
  author={Zheng, Da and Ma, Chao and Wang, Minjie and Zhou, Jinjing and Su, Qidong and Song, Xiang and Gan, Quan and Zhang, Zheng and Karypis, George},
  booktitle={2020 IEEE/ACM 10th Workshop on Irregular Applications: Architectures and Algorithms (IA3)},
  pages={36--44},
  year={2020},
  organization={IEEE}
}

@article{karypis1998fast,
  title={A fast and high quality multilevel scheme for partitioning irregular graphs},
  author={Karypis, George and Kumar, Vipin},
  journal={SIAM Journal on scientific Computing},
  volume={20},
  number={1},
  pages={359--392},
  year={1998},
  publisher={SIAM}
}

@article{demirci2022scalable,
  title={Scalable graph convolutional network training on distributed-memory systems},
  author={Demirci, Gunduz Vehbi and Haldar, Aparajita and Ferhatosmanoglu, Hakan},
  journal={arXiv preprint arXiv:2212.05009},
  year={2022}
}

@article{sajadinia2025shypar,
  title={SHyPar: A spectral coarsening approach to hypergraph partitioning},
  author={Sajadinia, Hamed and Aghdaei, Ali and Feng, Zhuo},
  journal={IEEE Transactions on Computer-Aided Design of Integrated Circuits and Systems},
  volume={45},
  number={2},
  pages={673--685},
  year={2025},
  publisher={IEEE}
}

@article{zhu2026mfspart,
  title={MFSPart: A Generalized Partitioning Framework for Multi-FPGA Systems and Its Ensemble-Based Extension},
  author={Zhu, Yugao and Fang, Wenji and Lu, Yao and Liu, Shang and Zhu, Yanzhen and Zhang, Qijun and Xie, Zhiyao},
  journal={IEEE Transactions on Computer-Aided Design of Integrated Circuits and Systems},
  year={2026},
  publisher={IEEE}
}

@article{van2024llamea,
  title={Llamea: A large language model evolutionary algorithm for automatically generating metaheuristics},
  author={Van Stein, Niki and B{\"a}ck, Thomas},
  journal={IEEE Transactions on Evolutionary Computation},
  volume={29},
  number={2},
  pages={331--345},
  year={2024},
  publisher={IEEE}
}

@inproceedings{lange2026shinkaevolve,
  title={Shinkaevolve: Towards open-ended and sample-efficient program evolution},
  author={Lange, Robert and Imajuku, Yuki and Cetin, Edoardo},
  booktitle={International Conference on Learning Representations},
  volume={2026},
  pages={74026--74078},
  year={2026}
}

@article{assumpccao2025codeevolve,
  title={CodeEvolve: an open source evolutionary coding agent for algorithmic discovery and optimization},
  author={Assump{\c{c}}{\~a}o, Henrique and Ferreira, Diego and Campos, Leandro and Murai, Fabricio},
  journal={arXiv preprint arXiv:2510.14150},
  year={2025}
}

@incollection{fiduccia1988linear,
  title={A linear-time heuristic for improving network partitions},
  author={Fiduccia, Charles M and Mattheyses, Robert M},
  booktitle={Papers on Twenty-five years of electronic design automation},
  pages={241--247},
  year={1988}
}

@article{heuer2019network,
  title={Network flow-based refinement for multilevel hypergraph partitioning},
  author={Heuer, Tobias and Sanders, Peter and Schlag, Sebastian},
  journal={Journal of Experimental Algorithmics (JEA)},
  volume={24},
  pages={1--36},
  year={2019},
  publisher={ACM New York, NY, USA}
}

@article{bustany2023k,
  title={K-SpecPart: Supervised embedding algorithms and cut overlay for improved hypergraph partitioning},
  author={Bustany, Ismail and Kahng, Andrew B and Koutis, Ioannis and Pramanik, Bodhisatta and Wang, Zhiang},
  journal={IEEE Transactions on Computer-Aided Design of Integrated Circuits and Systems},
  volume={43},
  number={4},
  pages={1232--1245},
  year={2023},
  publisher={IEEE}
}

@article{gottesburen2024scalable,
  title={Scalable high-quality hypergraph partitioning},
  author={Gottesb{\"u}ren, Lars and Heuer, Tobias and Maas, Nikolai and Sanders, Peter and Schlag, Sebastian},
  journal={ACM Transactions on Algorithms},
  volume={20},
  number={1},
  pages={1--54},
  year={2024},
  publisher={ACM, New York, NY}
}

@inproceedings{wang2000multi,
  title={Multi-way partitioning using bi-partition heuristics},
  author={Wang, Maogang and Lim, Sung and Cong, Jason and Sarrafzadeh, Majid},
  booktitle={Proceedings of the 2000 Asia and South Pacific Design Automation Conference},
  pages={667},
  year={2000}
}

@inproceedings{maleki2021bipart,
  title={Bipart: a parallel and deterministic hypergraph partitioner},
  author={Maleki, Sepideh and Agarwal, Udit and Burtscher, Martin and Pingali, Keshav},
  booktitle={Proceedings of the 26th ACM SIGPLAN Symposium on Principles and Practice of Parallel Programming},
  pages={161--174},
  year={2021}
}

@inproceedings{guan2026sighp,
  title={SIGHP: Scalable Information-Guided Hypergraph Partitioner},
  author={Guan, Huhao and Ding, Zezhong and Ke, Ao and Xie, Xike and Zhou, Kevin S},
  booktitle={Proceedings of the 32nd ACM SIGKDD Conference on Knowledge Discovery and Data Mining V. 1},
  pages={336--347},
  year={2026}
}
\bibliographystyle{iclr2027_conference}

\appendix
\section{Benchmark instances}
\label{app:datasets}

Table~\ref{tab:datasets} lists the size of every instance in the two suites, as read from the \texttt{.hgr} files we partition: ISPD98~\citep{alpert1998ispd98} spans $13$k to $211$k vertices and Titan23~\citep{murray2013titan} $92$k to $1.09$M.

\begin{table}[htbp]
\caption{The benchmark instances: number of vertices, nets and pins of every \texttt{.hgr} file used, each suite ordered by size. Instances marked $^{\dagger}$ appear in the training grid.}
\label{tab:datasets}
\centering
\footnotesize
\setlength{\tabcolsep}{4pt}
\renewcommand{\arraystretch}{1.2}
\setlength{\aboverulesep}{0pt}
\setlength{\belowrulesep}{0pt}
\begin{tabular}{lrrr|lrrr}
\toprule
\multicolumn{4}{c|}{\textbf{ISPD98}} & \multicolumn{4}{c}{\textbf{Titan23}} \\
\cmidrule(lr){1-4}\cmidrule(lr){5-8}
\textbf{Instance} & \textbf{Vertices} & \textbf{Nets} & \textbf{Pins}
  & \textbf{Instance} & \textbf{Vertices} & \textbf{Nets} & \textbf{Pins} \\
\midrule
\texttt{ibm01}$^{\dagger}$ & 12,752 & 14,111 & 50,566 & \texttt{sparcT1\_core} & 91,976 & 92,827 & 503,922 \\
\texttt{ibm02} & 19,601 & 19,584 & 81,199 & \texttt{neuron}$^{\dagger}$ & 92,290 & 125,305 & 453,181 \\
\texttt{ibm03} & 23,136 & 27,401 & 93,573 & \texttt{stereo\_vision} & 94,050 & 127,085 & 414,259 \\
\texttt{ibm04} & 27,507 & 31,970 & 105,859 & \texttt{des90} & 111,221 & 139,557 & 771,009 \\
\texttt{ibm05}$^{\dagger}$ & 29,347 & 28,446 & 126,308 & \texttt{SLAM\_spheric} & 113,115 & 142,408 & 637,880 \\
\texttt{ibm06} & 32,498 & 34,826 & 128,182 & \texttt{cholesky\_mc}$^{\dagger}$ & 113,250 & 144,948 & 622,678 \\
\texttt{ibm07} & 45,926 & 48,117 & 175,639 & \texttt{segmentation} & 138,295 & 179,051 & 801,427 \\
\texttt{ibm08} & 51,309 & 50,513 & 204,890 & \texttt{bitonic\_mesh} & 192,064 & 235,328 & 1,364,768 \\
\texttt{ibm09}$^{\dagger}$ & 53,395 & 60,902 & 222,088 & \texttt{dart} & 202,354 & 223,301 & 1,133,096 \\
\texttt{ibm10} & 69,429 & 75,196 & 297,567 & \texttt{openCV}$^{\dagger}$ & 217,453 & 284,108 & 1,273,473 \\
\texttt{ibm11} & 70,558 & 81,454 & 280,786 & \texttt{stap\_qrd} & 240,240 & 290,123 & 1,260,458 \\
\texttt{ibm12} & 71,076 & 77,240 & 317,760 & \texttt{minres}$^{\dagger}$ & 261,359 & 320,540 & 1,309,022 \\
\texttt{ibm13}$^{\dagger}$ & 84,199 & 99,666 & 357,075 & \texttt{cholesky\_bdti} & 266,422 & 342,688 & 1,410,151 \\
\texttt{ibm14} & 147,605 & 152,772 & 546,816 & \texttt{denoise} & 275,638 & 356,848 & 1,610,717 \\
\texttt{ibm15} & 161,570 & 186,608 & 715,823 & \texttt{sparcT2\_core} & 300,109 & 302,663 & 1,615,849 \\
\texttt{ibm16} & 183,484 & 190,048 & 778,823 & \texttt{gsm\_switch}$^{\dagger}$ & 493,260 & 507,821 & 2,712,782 \\
\texttt{ibm17}$^{\dagger}$ & 185,495 & 189,581 & 860,036 & \texttt{mes\_noc} & 547,544 & 577,664 & 3,187,553 \\
\texttt{ibm18} & 210,613 & 201,920 & 819,697 & \texttt{LU230} & 574,372 & 669,477 & 2,996,579 \\
& & & & \texttt{LU\_Network} & 635,456 & 726,999 & 3,331,887 \\
& & & & \texttt{sparcT1\_chip2} & 820,886 & 821,274 & 4,031,921 \\
& & & & \texttt{directrf} & 931,275 & 1,374,742 & 4,812,506 \\
& & & & \texttt{bitcoin\_miner} & 1,089,284 & 1,448,151 & 4,557,197 \\
\bottomrule
\end{tabular}
\end{table}
\section{Full per-instance results}
\label{app:full}

This appendix gives the raw per-instance measurements behind Tables~\ref{tab:main} and~\ref{tab:titan}. Every system is run single-threaded on the same machine, with $k \in \{2,3,4\}$, $\varepsilon = 0.02$ and seeds $1$--$3$. Column headings abbreviate the three systems: \textbf{hM} is hMETIS~\citep{karypis1997multilevel} 2.0pre1, \textbf{KaHy} is KaHyPar~\citep{schlag2023high} with its \texttt{cut\_kKaHyPar\_sea20.ini} configuration, and \textbf{EvoPart} is the evolved partitioner of \secref{sec:exp-main}. In every cell the lowest of the three values is set in bold. Instances are listed in the order of Table~\ref{tab:datasets}, i.e.\ by size within each suite.

Instances marked $^{\dagger}$ belong to the training grid, five in ISPD98 and five in Titan23. The remaining $13$ ISPD98 and $17$ Titan23 instances never produced feedback for the evolution, so the unmarked rows can be read as a pure holdout.

Cuts are cut-net counts (lower is better). Tables~\ref{tab:app-ispd-avg} and~\ref{tab:app-titan-avg} report the mean over the three seeds, Tables~\ref{tab:app-ispd-best} and~\ref{tab:app-titan-best} the best of the three, and Tables~\ref{tab:app-ispd-time} and~\ref{tab:app-titan-time} the mean wall time in seconds.

\begin{table}[htbp]
\caption{ISPD98 --- average cut over three seeds.}
\label{tab:app-ispd-avg}
\centering
\scriptsize
\setlength{\tabcolsep}{4pt}
\centering
\footnotesize
\setlength{\tabcolsep}{4pt}
\renewcommand{\arraystretch}{1.2}
\setlength{\aboverulesep}{0pt}
\setlength{\belowrulesep}{0pt}
\begin{tabular}{l|rrr|rrr|rrr}
\toprule
\multirow{2}{*}{\textbf{Instance}}
  & \multicolumn{3}{c|}{$\bm{k=2}$}
  & \multicolumn{3}{c|}{$\bm{k=3}$}
  & \multicolumn{3}{c}{$\bm{k=4}$} \\
\cmidrule(lr){2-4}\cmidrule(lr){5-7}\cmidrule(lr){8-10}
  & \textbf{hM} & \textbf{KaHy} & \textbf{EvoPart}
  & \textbf{hM} & \textbf{KaHy} & \textbf{EvoPart}
  & \textbf{hM} & \textbf{KaHy} & \textbf{EvoPart} \\
\midrule
\texttt{ibm01}$^\dagger$ & 206 & \textbf{203} & 224 & 367 & 364 & \textbf{362} & \textbf{509} & 549 & 550\\
\texttt{ibm02} & 362 & \textbf{351} & 353 & 369 & 369 & \textbf{365} & 699 & 792 & \textbf{669}\\
\texttt{ibm03} & \textbf{962} & 986 & \textbf{962} & 1527 & \textbf{1508} & 1640 & 1740 & 1723 & \textbf{1721}\\
\texttt{ibm04} & 599 & 605 & \textbf{594} & 1251 & 1230 & \textbf{1229} & 1686 & 1667 & \textbf{1651}\\
\texttt{ibm05}$^\dagger$ & 1731 & \textbf{1728} & 1732 & 2735 & \textbf{2691} & 2692 & 3065 & 3017 & \textbf{3008}\\
\texttt{ibm06} & \textbf{1003} & 1008 & 1004 & 1312 & 1309 & \textbf{1301} & 1537 & 1687 & \textbf{1535}\\
\texttt{ibm07} & 986 & 988 & \textbf{967} & 1951 & 1873 & \textbf{1808} & 2289 & \textbf{2193} & 2221\\
\texttt{ibm08} & 1159 & 1145 & \textbf{1141} & \textbf{2015} & 2099 & 2029 & 2436 & 2414 & \textbf{2388}\\
\texttt{ibm09}$^\dagger$ & \textbf{628} & 637 & 634 & 1530 & \textbf{1442} & 1446 & 1729 & \textbf{1678} & 1724\\
\texttt{ibm10} & 1345 & 1369 & \textbf{1308} & 2032 & 2051 & \textbf{1904} & 2539 & 2594 & \textbf{2515}\\
\texttt{ibm11} & \textbf{1073} & 1193 & 1119 & \textbf{1833} & 1848 & 1904 & 2559 & 2553 & \textbf{2535}\\
\texttt{ibm12} & 2102 & \textbf{2066} & 2071 & 3033 & \textbf{2935} & 2936 & 4104 & \textbf{3977} & 4016\\
\texttt{ibm13}$^\dagger$ & 864 & \textbf{850} & 860 & 1449 & \textbf{1397} & 1411 & \textbf{1916} & 2054 & 2015\\
\texttt{ibm14} & 1923 & 1956 & \textbf{1857} & \textbf{2840} & 2846 & 2841 & 3440 & \textbf{3365} & 3441\\
\texttt{ibm15} & \textbf{2840} & 2841 & 2936 & \textbf{4269} & 4466 & 4596 & 4984 & \textbf{4935} & 5079\\
\texttt{ibm16} & \textbf{2062} & 2074 & 2149 & 3242 & 3520 & \textbf{3187} & 4328 & \textbf{4291} & 4397\\
\texttt{ibm17}$^\dagger$ & 2433 & \textbf{2390} & 2427 & 4519 & \textbf{4426} & 4440 & 6050 & 6115 & \textbf{5597}\\
\texttt{ibm18} & 1989 & 2032 & \textbf{1832} & 2848 & \textbf{2742} & 3015 & 3348 & \textbf{3075} & 3240\\
\bottomrule
\end{tabular}

\end{table}

\begin{table}[htbp]
\caption{ISPD98 --- best cut of three seeds.}
\label{tab:app-ispd-best}
\centering
\scriptsize
\setlength{\tabcolsep}{4pt}
\centering
\footnotesize
\setlength{\tabcolsep}{4pt}
\renewcommand{\arraystretch}{1.2}
\setlength{\aboverulesep}{0pt}
\setlength{\belowrulesep}{0pt}
\begin{tabular}{l|rrr|rrr|rrr}
\toprule
\multirow{2}{*}{\textbf{Instance}}
  & \multicolumn{3}{c|}{$\bm{k=2}$}
  & \multicolumn{3}{c|}{$\bm{k=3}$}
  & \multicolumn{3}{c}{$\bm{k=4}$} \\
\cmidrule(lr){2-4}\cmidrule(lr){5-7}\cmidrule(lr){8-10}
  & \textbf{hM} & \textbf{KaHy} & \textbf{EvoPart}
  & \textbf{hM} & \textbf{KaHy} & \textbf{EvoPart}
  & \textbf{hM} & \textbf{KaHy} & \textbf{EvoPart} \\
\midrule
ibm01$^\dagger$ & 206 & \textbf{203} & \textbf{203} & 364 & \textbf{359} & 361 & \textbf{506} & 545 & 532\\
ibm02 & 357 & \textbf{350} & 351 & 364 & \textbf{362} & 365 & 650 & 694 & \textbf{637}\\
ibm03 & 960 & 960 & \textbf{957} & 1516 & \textbf{1469} & 1604 & 1733 & 1715 & \textbf{1713}\\
ibm04 & 598 & 596 & \textbf{593} & 1248 & 1225 & \textbf{1208} & 1675 & 1664 & \textbf{1632}\\
ibm05$^\dagger$ & 1728 & 1727 & \textbf{1725} & 2726 & \textbf{2649} & 2651 & 3040 & 3008 & \textbf{2989}\\
ibm06 & 990 & 986 & \textbf{983} & 1299 & \textbf{1298} & 1300 & 1525 & \textbf{1490} & 1493\\
ibm07 & 976 & 970 & \textbf{946} & 1930 & 1865 & \textbf{1776} & 2279 & \textbf{2168} & 2199\\
ibm08 & 1150 & \textbf{1140} & \textbf{1140} & 2010 & 2088 & \textbf{1987} & 2427 & 2395 & \textbf{2362}\\
ibm09$^\dagger$ & 627 & \textbf{625} & 634 & 1516 & 1439 & \textbf{1402} & 1722 & \textbf{1676} & 1707\\
ibm10 & 1326 & 1369 & \textbf{1295} & 1984 & 1929 & \textbf{1891} & \textbf{2473} & 2506 & 2491\\
ibm11 & 1068 & \textbf{1066} & 1070 & 1809 & \textbf{1788} & 1834 & 2548 & 2521 & \textbf{2487}\\
ibm12 & 2078 & \textbf{1966} & 2071 & 2971 & \textbf{2814} & 2924 & 4022 & \textbf{3925} & 3965\\
ibm13$^\dagger$ & 853 & \textbf{848} & \textbf{848} & 1415 & \textbf{1346} & 1360 & \textbf{1882} & 1998 & 1989\\
ibm14 & 1920 & 1950 & \textbf{1850} & 2823 & \textbf{2765} & 2777 & 3397 & \textbf{3238} & 3421\\
ibm15 & 2836 & 2822 & \textbf{2743} & \textbf{4088} & 4363 & 4406 & 4949 & \textbf{4859} & 5056\\
ibm16 & \textbf{2020} & 2025 & 2060 & 3223 & 3224 & \textbf{3132} & 4273 & \textbf{4225} & 4321\\
ibm17$^\dagger$ & 2421 & \textbf{2341} & 2357 & 4400 & \textbf{4266} & 4403 & 5953 & 6102 & \textbf{5588}\\
ibm18 & 1958 & 1916 & \textbf{1825} & 2721 & \textbf{2502} & 2761 & 3272 & \textbf{3026} & 3219\\
\bottomrule
\end{tabular}

\end{table}

\begin{table}[htbp]
\caption{ISPD98 --- average wall time over three seeds, in seconds, single-threaded.}
\label{tab:app-ispd-time}
\centering
\scriptsize
\setlength{\tabcolsep}{4pt}
\centering
\footnotesize
\setlength{\tabcolsep}{4pt}
\renewcommand{\arraystretch}{1.2}
\setlength{\aboverulesep}{0pt}
\setlength{\belowrulesep}{0pt}
\begin{tabular}{l|rrr|rrr|rrr}
\toprule
\multirow{2}{*}{\textbf{Instance}}
  & \multicolumn{3}{c|}{$\bm{k=2}$}
  & \multicolumn{3}{c|}{$\bm{k=3}$}
  & \multicolumn{3}{c}{$\bm{k=4}$} \\
\cmidrule(lr){2-4}\cmidrule(lr){5-7}\cmidrule(lr){8-10}
  & \textbf{hM} & \textbf{KaHy} & \textbf{EvoPart}
  & \textbf{hM} & \textbf{KaHy} & \textbf{EvoPart}
  & \textbf{hM} & \textbf{KaHy} & \textbf{EvoPart} \\
\midrule
ibm01$^\dagger$ & 1.18 & \textbf{0.66} & 1.05 & 1.14 & \textbf{0.58} & 3.10 & 2.07 & \textbf{1.10} & 3.31\\
ibm02 & 2.57 & \textbf{0.88} & 1.18 & 3.37 & \textbf{1.45} & 4.48 & 3.28 & \textbf{1.58} & 5.64\\
ibm03 & 2.22 & \textbf{0.96} & 1.19 & 2.92 & \textbf{1.69} & 4.59 & \textbf{2.57} & 2.67 & 5.68\\
ibm04 & 2.83 & \textbf{1.00} & 1.17 & 3.03 & \textbf{2.07} & 6.34 & 3.96 & \textbf{1.71} & 5.90\\
ibm05$^\dagger$ & 5.16 & \textbf{2.07} & 2.07 & 6.19 & \textbf{2.49} & 6.12 & 7.31 & \textbf{3.44} & 9.02\\
ibm06 & 3.83 & 1.72 & \textbf{1.52} & 3.88 & \textbf{1.84} & 7.27 & 4.53 & \textbf{2.62} & 7.66\\
ibm07 & 3.62 & 2.76 & \textbf{2.20} & 5.33 & \textbf{4.00} & 8.90 & 5.16 & \textbf{2.93} & 10.18\\
ibm08 & 5.59 & 2.28 & \textbf{2.08} & 6.26 & \textbf{4.71} & 10.88 & 7.27 & \textbf{3.89} & 11.08\\
ibm09$^\dagger$ & 4.43 & 2.08 & \textbf{1.80} & 4.32 & \textbf{2.89} & 8.95 & 5.84 & \textbf{2.87} & 11.19\\
ibm10 & 7.46 & \textbf{2.52} & 3.02 & 8.43 & \textbf{3.45} & 11.10 & 9.05 & \textbf{5.64} & 16.21\\
ibm11 & 5.64 & 4.26 & \textbf{2.39} & 5.45 & \textbf{3.10} & 10.91 & 7.54 & \textbf{4.25} & 15.46\\
ibm12 & 9.11 & \textbf{2.93} & 3.33 & 9.25 & \textbf{5.01} & 13.29 & 10.60 & \textbf{5.59} & 20.09\\
ibm13$^\dagger$ & 7.26 & 2.99 & \textbf{2.82} & 8.67 & \textbf{3.75} & 13.29 & 9.62 & \textbf{5.22} & 15.62\\
ibm14 & 15.98 & 6.29 & \textbf{4.94} & 15.16 & \textbf{7.49} & 25.13 & 18.67 & \textbf{13.83} & 26.74\\
ibm15 & 21.32 & 8.80 & \textbf{4.95} & 19.48 & \textbf{11.60} & 20.58 & 23.55 & \textbf{10.73} & 30.36\\
ibm16 & 21.56 & 10.84 & \textbf{4.93} & 25.09 & \textbf{10.11} & 27.11 & 23.64 & \textbf{13.87} & 31.90\\
ibm17$^\dagger$ & 29.49 & 10.05 & \textbf{5.74} & 32.18 & \textbf{12.10} & 34.60 & 34.67 & \textbf{15.39} & 37.45\\
ibm18 & 25.49 & 8.41 & \textbf{5.43} & 27.86 & \textbf{11.12} & 28.02 & 30.39 & \textbf{11.45} & 37.87\\
\bottomrule
\end{tabular}

\end{table}

\begin{table}[htbp]
\caption{Titan23 --- average cut over three seeds.}
\label{tab:app-titan-avg}
\centering
\scriptsize
\setlength{\tabcolsep}{4pt}
\centering
\footnotesize
\setlength{\tabcolsep}{4pt}
\renewcommand{\arraystretch}{1.2}
\setlength{\aboverulesep}{0pt}
\setlength{\belowrulesep}{0pt}
\begin{tabular}{l|rrr|rrr|rrr}
\toprule
\multirow{2}{*}{\textbf{Instance}}
  & \multicolumn{3}{c|}{$\bm{k=2}$}
  & \multicolumn{3}{c|}{$\bm{k=3}$}
  & \multicolumn{3}{c}{$\bm{k=4}$} \\
\cmidrule(lr){2-4}\cmidrule(lr){5-7}\cmidrule(lr){8-10}
  & \textbf{hM} & \textbf{KaHy} & \textbf{EvoPart}
  & \textbf{hM} & \textbf{KaHy} & \textbf{EvoPart}
  & \textbf{hM} & \textbf{KaHy} & \textbf{EvoPart} \\
\midrule
sparcT1\_core & 1034 & 1305 & \textbf{988} & 2353 & 2156 & \textbf{1993} & 2737 & 2760 & \textbf{2356}\\
neuron$^\dagger$ & 361 & 279 & \textbf{263} & 524 & 473 & \textbf{402} & 603 & 487 & \textbf{419}\\
stereo\_vision & 178 & \textbf{169} & 175 & \textbf{350} & 418 & 354 & 467 & 494 & \textbf{452}\\
des90 & \textbf{380} & 466 & 500 & 562 & 649 & \textbf{537} & 789 & 829 & \textbf{785}\\
SLAM\_spheric & \textbf{1061} & \textbf{1061} & \textbf{1061} & 3073 & 3258 & \textbf{2990} & \textbf{3480} & 3491 & 3576\\
cholesky\_mc$^\dagger$ & 357 & 392 & \textbf{310} & 1046 & 987 & \textbf{827} & 1148 & 1103 & \textbf{1086}\\
segmentation & 164 & 182 & \textbf{143} & 543 & 576 & \textbf{520} & 620 & 592 & \textbf{559}\\
bitonic\_mesh & 598 & 610 & \textbf{587} & 930 & 1148 & \textbf{928} & \textbf{1181} & 1297 & 1210\\
dart & 828 & 850 & \textbf{799} & 1318 & 1409 & \textbf{1180} & 1490 & 1489 & \textbf{1381}\\
openCV$^\dagger$ & \textbf{474} & 743 & 579 & 585 & 891 & \textbf{580} & 674 & 856 & \textbf{613}\\
stap\_qrd & 421 & 463 & \textbf{407} & \textbf{538} & 601 & 554 & 838 & 838 & \textbf{742}\\
minres$^\dagger$ & \textbf{246} & 249 & 250 & 395 & 398 & \textbf{387} & 467 & 559 & \textbf{457}\\
cholesky\_bdti & 1236 & 1311 & \textbf{1163} & 1997 & 2390 & \textbf{1755} & 2037 & 2181 & \textbf{1885}\\
denoise & 554 & 493 & \textbf{457} & 860 & 856 & \textbf{822} & 1130 & 1164 & \textbf{998}\\
sparcT2\_core & 1213 & \textbf{1189} & 1229 & 3131 & 2647 & \textbf{2225} & 3591 & 3039 & \textbf{3004}\\
gsm\_switch$^\dagger$ & 4959 & \textbf{1732} & \textbf{1732} & 5246 & \textbf{2720} & 3365 & 5465 & 3753 & \textbf{3570}\\
mes\_noc & 723 & \textbf{701} & 909 & \textbf{1202} & 1403 & 1220 & 1566 & \textbf{1443} & 1514\\
LU230 & \textbf{3533} & 3597 & 3599 & \textbf{4781} & 6148 & 4995 & \textbf{5882} & 6235 & 6462\\
LU\_Network & \textbf{654} & 703 & 679 & 1178 & 1026 & \textbf{1009} & 1885 & 1738 & \textbf{1554}\\
sparcT1\_chip2 & 1218 & 1120 & \textbf{1012} & 1952 & 1688 & \textbf{1404} & 2337 & 1891 & \textbf{1644}\\
directrf & \textbf{586} & 664 & 665 & 749 & 1079 & \textbf{729} & \textbf{1127} & 1339 & 1200\\
bitcoin\_miner & 1580 & 1570 & \textbf{1539} & 2666 & 2395 & \textbf{2322} & 3320 & 3108 & \textbf{3036}\\
\bottomrule
\end{tabular}

\end{table}

\begin{table}[htbp]
\caption{Titan23 --- best cut of three seeds.}
\label{tab:app-titan-best}
\centering
\scriptsize
\setlength{\tabcolsep}{4pt}
\centering
\footnotesize
\setlength{\tabcolsep}{4pt}
\renewcommand{\arraystretch}{1.2}
\setlength{\aboverulesep}{0pt}
\setlength{\belowrulesep}{0pt}
\begin{tabular}{l|rrr|rrr|rrr}
\toprule
\multirow{2}{*}{\textbf{Instance}}
  & \multicolumn{3}{c|}{$\bm{k=2}$}
  & \multicolumn{3}{c|}{$\bm{k=3}$}
  & \multicolumn{3}{c}{$\bm{k=4}$} \\
\cmidrule(lr){2-4}\cmidrule(lr){5-7}\cmidrule(lr){8-10}
  & \textbf{hM} & \textbf{KaHy} & \textbf{EvoPart}
  & \textbf{hM} & \textbf{KaHy} & \textbf{EvoPart}
  & \textbf{hM} & \textbf{KaHy} & \textbf{EvoPart} \\
\midrule
sparcT1\_core & 989 & 1221 & \textbf{984} & 2296 & 1965 & \textbf{1822} & 2676 & 2676 & \textbf{2304}\\
neuron$^\dagger$ & 315 & 245 & \textbf{243} & 505 & 457 & \textbf{396} & 570 & 464 & \textbf{416}\\
stereo\_vision & 175 & \textbf{169} & 171 & \textbf{343} & 394 & 353 & 466 & 484 & \textbf{440}\\
des90 & \textbf{380} & 435 & 485 & \textbf{514} & 575 & 534 & 758 & 778 & \textbf{752}\\
SLAM\_spheric & \textbf{1061} & \textbf{1061} & \textbf{1061} & \textbf{2905} & 3111 & 2981 & 3441 & \textbf{3353} & 3475\\
cholesky\_mc$^\dagger$ & 317 & 371 & \textbf{306} & 964 & 950 & \textbf{823} & 1106 & \textbf{1080} & 1082\\
segmentation & 144 & 144 & \textbf{136} & 524 & 540 & \textbf{478} & 572 & 556 & \textbf{540}\\
bitonic\_mesh & 586 & 594 & \textbf{585} & 928 & 1022 & \textbf{925} & 1153 & 1164 & \textbf{1094}\\
dart & 820 & \textbf{784} & 798 & 1273 & 1336 & \textbf{1166} & 1466 & 1419 & \textbf{1361}\\
openCV$^\dagger$ & \textbf{463} & 689 & 544 & 568 & 798 & \textbf{546} & 652 & 814 & \textbf{586}\\
stap\_qrd & 399 & 456 & \textbf{383} & \textbf{534} & 545 & 539 & 825 & 816 & \textbf{716}\\
minres$^\dagger$ & 243 & \textbf{238} & 239 & 382 & 379 & \textbf{373} & 450 & 533 & \textbf{449}\\
cholesky\_bdti & 1176 & \textbf{1163} & \textbf{1163} & 1913 & 2344 & \textbf{1728} & 1947 & 2068 & \textbf{1876}\\
denoise & 529 & 460 & \textbf{456} & 828 & 820 & \textbf{797} & 1019 & 1145 & \textbf{908}\\
sparcT2\_core & 1189 & \textbf{1187} & 1196 & 2887 & 2526 & \textbf{2187} & 3329 & 2985 & \textbf{2967}\\
gsm\_switch$^\dagger$ & 4944 & \textbf{1691} & 1715 & 5225 & \textbf{2683} & 3247 & 5422 & \textbf{3510} & 3536\\
mes\_noc & \textbf{698} & \textbf{698} & 840 & 1179 & 1264 & \textbf{1154} & 1547 & \textbf{1377} & 1424\\
LU230 & 3493 & 3580 & \textbf{3399} & \textbf{4751} & 5854 & 4770 & \textbf{5696} & 5864 & 6317\\
LU\_Network & 641 & \textbf{612} & 652 & 1109 & \textbf{932} & 961 & 1777 & 1667 & \textbf{1526}\\
sparcT1\_chip2 & 1000 & 1083 & \textbf{953} & 1843 & 1582 & \textbf{1382} & 2107 & 1726 & \textbf{1613}\\
directrf & \textbf{573} & 663 & 662 & 737 & 780 & \textbf{728} & \textbf{1083} & 1254 & 1120\\
bitcoin\_miner & \textbf{1514} & 1568 & 1521 & 2636 & 2314 & \textbf{2310} & 3204 & 3007 & \textbf{2949}\\
\bottomrule
\end{tabular}

\end{table}

\begin{table}[htbp]
\caption{Titan23 --- average wall time over three seeds, in seconds, single-threaded.}
\label{tab:app-titan-time}
\centering
\scriptsize
\setlength{\tabcolsep}{4pt}
\centering
\footnotesize
\setlength{\tabcolsep}{4pt}
\renewcommand{\arraystretch}{1.2}
\setlength{\aboverulesep}{0pt}
\setlength{\belowrulesep}{0pt}
\begin{tabular}{l|rrr|rrr|rrr}
\toprule
\multirow{2}{*}{\textbf{Instance}}
  & \multicolumn{3}{c|}{$\bm{k=2}$}
  & \multicolumn{3}{c|}{$\bm{k=3}$}
  & \multicolumn{3}{c}{$\bm{k=4}$} \\
\cmidrule(lr){2-4}\cmidrule(lr){5-7}\cmidrule(lr){8-10}
  & \textbf{hM} & \textbf{KaHy} & \textbf{EvoPart}
  & \textbf{hM} & \textbf{KaHy} & \textbf{EvoPart}
  & \textbf{hM} & \textbf{KaHy} & \textbf{EvoPart} \\
\midrule
sparcT1\_core & 10.43 & 137.87 & \textbf{7.31} & \textbf{11.14} & 195.57 & 30.00 & \textbf{12.55} & 266.49 & 35.83\\
neuron$^\dagger$ & 5.46 & 112.50 & \textbf{1.97} & \textbf{6.14} & 155.29 & 10.96 & \textbf{6.95} & 222.52 & 13.03\\
stereo\_vision & 5.48 & 2.99 & \textbf{2.26} & 5.47 & \textbf{4.82} & 12.33 & 5.77 & \textbf{5.21} & 17.28\\
des90 & 14.44 & 131.51 & \textbf{4.79} & \textbf{12.68} & 185.67 & 28.20 & \textbf{13.02} & 221.25 & 34.81\\
SLAM\_spheric & 13.40 & 26.00 & \textbf{3.63} & 18.50 & 43.15 & \textbf{17.77} & \textbf{18.51} & 72.82 & 21.30\\
cholesky\_mc$^\dagger$ & 8.72 & 8.02 & \textbf{3.06} & \textbf{11.28} & 13.31 & 23.24 & \textbf{13.02} & 14.54 & 26.51\\
segmentation & 12.72 & 14.71 & \textbf{4.67} & \textbf{12.17} & 18.24 & 25.03 & \textbf{12.78} & 24.15 & 27.73\\
bitonic\_mesh & 21.27 & 76.09 & \textbf{7.14} & \textbf{23.48} & 110.71 & 37.60 & \textbf{25.85} & 145.40 & 53.77\\
dart & 14.67 & 89.85 & \textbf{7.31} & \textbf{16.74} & 137.99 & 48.40 & \textbf{18.12} & 178.85 & 54.54\\
openCV$^\dagger$ & 12.27 & 76.23 & \textbf{7.96} & \textbf{13.89} & 113.67 & 40.69 & \textbf{14.95} & 149.28 & 47.21\\
stap\_qrd & 22.90 & 17.41 & \textbf{5.66} & \textbf{22.77} & 22.82 & 28.87 & \textbf{21.46} & 28.77 & 49.18\\
minres$^\dagger$ & 18.45 & 19.31 & \textbf{8.44} & \textbf{20.52} & 25.87 & 36.16 & \textbf{23.57} & 32.42 & 46.30\\
cholesky\_bdti & 24.98 & 41.52 & \textbf{7.23} & \textbf{26.49} & 81.75 & 49.56 & \textbf{34.14} & 83.28 & 50.97\\
denoise & 30.46 & 40.70 & \textbf{12.89} & \textbf{32.06} & 53.82 & 47.06 & \textbf{29.43} & 71.05 & 54.63\\
sparcT2\_core & 40.10 & 32.59 & \textbf{13.47} & \textbf{48.39} & 67.07 & 85.71 & \textbf{49.16} & 81.95 & 110.63\\
gsm\_switch$^\dagger$ & 33.45 & 308.52 & \textbf{17.78} & \textbf{36.27} & 442.90 & 99.95 & \textbf{42.41} & 697.39 & 123.19\\
mes\_noc & 61.20 & 132.57 & \textbf{26.79} & \textbf{63.65} & 184.74 & 136.87 & \textbf{64.45} & 228.82 & 149.08\\
LU230 & 60.64 & 854.53 & \textbf{23.91} & \textbf{61.03} & 1092.66 & 126.99 & \textbf{65.42} & 1670.78 & 132.59\\
LU\_Network & 73.14 & 160.06 & \textbf{13.24} & \textbf{71.74} & 211.14 & 110.93 & \textbf{90.15} & 378.60 & 142.01\\
sparcT1\_chip2 & 104.43 & 308.14 & \textbf{29.60} & \textbf{97.46} & 480.64 & 181.58 & \textbf{126.37} & 1363.57 & 211.19\\
directrf & 158.40 & 130.96 & \textbf{28.34} & 148.15 & 132.11 & \textbf{130.28} & \textbf{160.91} & 175.19 & 182.61\\
bitcoin\_miner & 268.89 & 627.63 & \textbf{24.36} & 237.56 & 996.26 & \textbf{148.93} & \textbf{180.11} & 641.71 & 197.17\\
\bottomrule
\end{tabular}

\end{table}

\clearpage

\section{Full per-instance results at \texorpdfstring{$k \in \{5,6,7,8\}$}{k = 5, 6, 7, 8}}
\label{app:k58}

\begin{figure}[h]
\centering
\includegraphics[width=\textwidth]{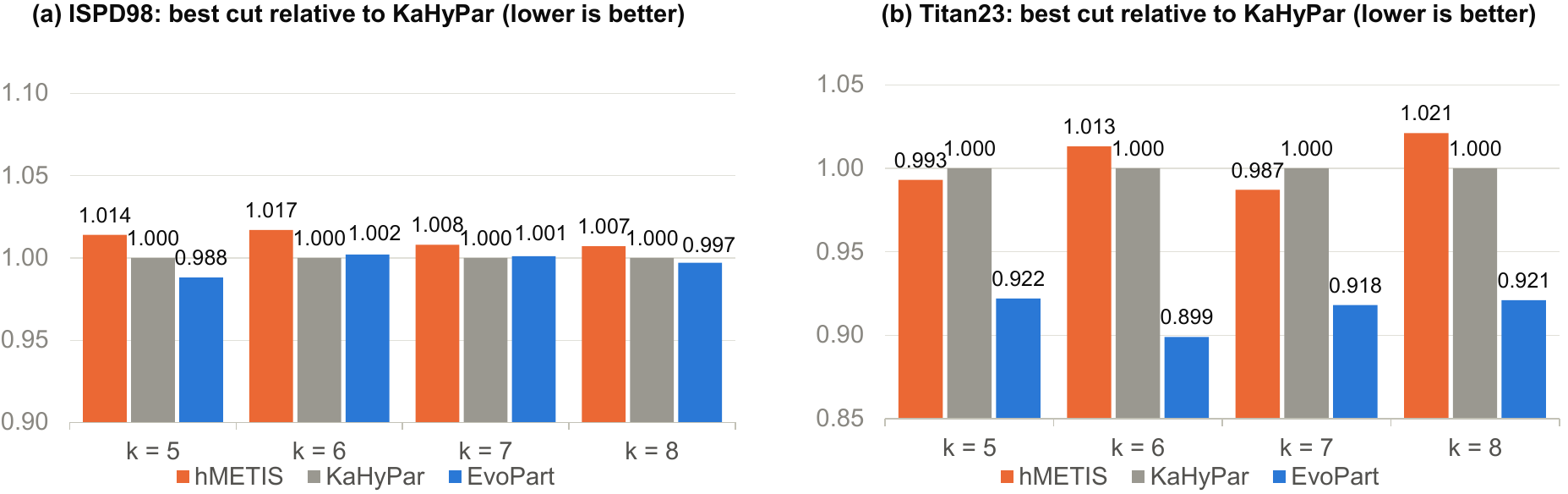}
\caption{Best cut of three seeds at $k \in \{5,6,7,8\}$, geometric means of per-instance ratios normalized to KaHyPar ($=1.00$; lower is better), on (a)~ISPD98 and (b)~Titan23.}
\label{fig:k58-best}
\end{figure}

Figure~\ref{fig:k58-best} repeats Figure~\ref{fig:k58} for the best cut of the three seeds. The ordering of the systems is the same as for the average cut: on ISPD98 the three are within $2\%$ of one another, and on Titan23 EvoPart is $8$--$10\%$ below KaHyPar and $7$--$11\%$ below hMETIS.

\section{How measurements shaped the design}
\label{app:feedback}

This appendix gives two examples of how the measurement feedback of the evolution loop shapes a child, one for each kind of feedback: the measurements the evaluator reports, such as the per-$k$ summary, and the program's own stdout.

\begin{itemize}[leftmargin=*]

\item \textbf{Iteration~$132$: per-$k$ summary.} The summary showed $k{=}3$ as the weakest column, with \texttt{gsm\_switch} the worst cell at a cut quality of $0.71$. The model noticed that for $k{=}3$ the top-level split is $1{:}2$ and that the side holding a single block was reserving balance slack it would never use, and stopped reserving it.

\item \textbf{Iteration~$189$: the program's own stdout.} The timing line printed by the program showed coarsening taking $61\%$ of the wall time and $144$ restarts over six bisections, i.e.\ every bisection used the full cap of $24$. The model added a rule that stops restarts after several consecutive failures. From the history of earlier programs it also saw that its parent lacked the flow refinement and the repeated pair sweeps of a better earlier program, a difference that ``cost $2.5\%$ of cut quality and bought only $0.016$ of time term --- a clearly losing trade at the stated exchange rate,'' and added both.

\end{itemize}

\section{connectivity metric}
\revised{EvoPart optimizes the cut-net metric only and contains no step aimed at the connectivity metric $(\lambda-1)$, in which a net that spans $\lambda$ blocks costs $\lambda-1$. For completeness, Table~\ref{tab:conn} reports this metric for all systems, recomputed on the partitions of Tables~\ref{tab:main} and \ref{tab:titan}. Since these partitions were all computed for the cut-net objective, $\lambda-1$ is a by-product here rather than what any of the systems was run to minimize. For $k=2$ the two metrics coincide, so the table covers $k\in\{3,4\}$. On ISPD98, EvoPart's connectivity is close to KaHyPar's, and hMETIS and K-SpecPart are lower. On Titan23, EvoPart has the lowest average connectivity at both values of $k$. A partitioner for the connectivity metric would require evolving with that objective, which the released harness supports after the corresponding changes to the score, the evaluator and the prompt.}

\begin{table}[h]
\caption{\revised{Connectivity ($\lambda-1$) for $k\in\{3,4\}$ on ISPD98 and Titan23, normalized to KaHyPar ($=1.000$), geometric means of per-instance ratios; lower is better. \emph{Avg} is the mean over the three seeds, \emph{Best} the best of the three. For $k=2$ the connectivity equals the cut size, so Tables~\ref{tab:main} and \ref{tab:titan} already report it. Running times are those of Tables~\ref{tab:main} and \ref{tab:titan}.}}
\label{tab:conn}
\centering
\small
\setlength{\tabcolsep}{5pt}
\renewcommand{\arraystretch}{1.2}
\setlength{\aboverulesep}{0pt}
\setlength{\belowrulesep}{0pt}
\begin{tabular}{l|cc|cc|cc|cc}
\toprule
\multirow{3}{*}{\textbf{System}}
  & \multicolumn{4}{c|}{\textbf{ISPD98}}
  & \multicolumn{4}{c}{\textbf{Titan23}} \\
\cmidrule(lr){2-5}\cmidrule(lr){6-9}
  & \multicolumn{2}{c|}{$\bm{k=3}$}
  & \multicolumn{2}{c|}{$\bm{k=4}$}
  & \multicolumn{2}{c|}{$\bm{k=3}$}
  & \multicolumn{2}{c}{$\bm{k=4}$} \\
\cmidrule(lr){2-3}\cmidrule(lr){4-5}\cmidrule(lr){6-7}\cmidrule(lr){8-9}
  & \textbf{Avg} & \textbf{Best}
  & \textbf{Avg} & \textbf{Best}
  & \textbf{Avg} & \textbf{Best}
  & \textbf{Avg} & \textbf{Best} \\
\midrule
KaHyPar    & 1.000 & 1.000 & 1.000 & 1.000
           & 1.000 & 1.000 & 1.000 & 1.000 \\
hMETIS     & 0.967 & 0.976 & 0.959 & 0.964
           & 0.914 & 0.939 & 0.937 & 0.958 \\
Mt-KaHyPar & 1.040 & 1.037 & 1.033 & 1.048
           & 1.036 & 1.066 & 1.060 & 1.039 \\
PaToH      & 1.052 & 1.025 & 1.098 & 1.080
           & 0.954 & 0.995 & 0.958 & 0.961 \\
K-SpecPart & \textbf{0.947} & \textbf{0.952} & \textbf{0.951} & \textbf{0.954}
           & 0.882 & \textbf{0.911} & 0.887 & \textbf{0.875} \\
\midrule
\rowcolor{ourscolor}
EvoPart    & 1.002 & 0.986 & 1.021 & 1.027
           & \textbf{0.874} & 0.913 & \textbf{0.885} & 0.878 \\
\bottomrule
\end{tabular}
\end{table}

\section{Results at a larger imbalance}

\revised{We also compare all methods under a looser balance constraint, $\varepsilon=0.2$; Table~\ref{tab:eps} reports the results in the format of Tables~\ref{tab:main} and \ref{tab:titan}. Every partition of every system is verified by our evaluator to satisfy the balance constraint. EvoPart's average cut is the lowest, or tied for the lowest, in five of the six settings; on Titan23 at $k=2$, K-SpecPart is slightly lower at a much longer running time. hMETIS and PaToH fall behind at $k=3$ and $4$: we observe that their partitions stay close to balanced, i.e., they make little use of the relaxed constraint.}

\begin{table}[h]
\caption{\revised{Results at imbalance $\varepsilon=0.2$, in the format of Table~\ref{tab:main}: cut size and wall time normalized to KaHyPar ($=1.00$), geometric means of per-instance ratios; lower is better.  Every partition of every system is verified by our evaluator to satisfy the balance constraint.}}
\label{tab:eps}
\centering
\small
\setlength{\tabcolsep}{5pt}
\renewcommand{\arraystretch}{1.2}
\setlength{\aboverulesep}{0pt}
\setlength{\belowrulesep}{0pt}
\begin{tabular}{l|ccc|ccc|ccc}
\toprule
\multirow{2}{*}{\textbf{System}}
  & \multicolumn{3}{c|}{$\bm{k=2}$}
  & \multicolumn{3}{c|}{$\bm{k=3}$}
  & \multicolumn{3}{c}{$\bm{k=4}$} \\
\cmidrule(lr){2-4}\cmidrule(lr){5-7}\cmidrule(lr){8-10}
  & \textbf{Avg} & \textbf{Best} & \textbf{Time}
  & \textbf{Avg} & \textbf{Best} & \textbf{Time}
  & \textbf{Avg} & \textbf{Best} & \textbf{Time} \\
\midrule
\multicolumn{10}{l}{\textit{ISPD98}} \\
\midrule
KaHyPar   & 1.000 & 1.000 & 1.00
        & \textbf{1.000} & \textbf{1.000} & 1.00
        & 1.000 & 1.000 & 1.00 \\
hMETIS    & 1.008 & 1.019 & 1.22
        & 1.077 & 1.065 & 0.36
        & 1.057 & 1.052 & 0.71 \\
Mt-KaHyPar& 1.002 & 1.002 & 0.81
        & 1.016 & 1.005 & 0.30
        & 1.003 & 1.000 & 0.58 \\
PaToH     & 1.051 & 1.048 & \textbf{0.31}
        & 1.178 & 1.156 & \textbf{0.10}
        & 1.118 & 1.113 & \textbf{0.23} \\
K-SpecPart& 1.001 & 1.017 & 26.7
        & 1.057 & 1.053 & 7.80
        & 1.037 & 1.039 & 22.1 \\
\midrule
\rowcolor{ourscolor}
EvoPart   & \textbf{0.997} & \textbf{0.994} & 0.52
        & \textbf{1.000} & 1.004 & 0.63
        & \textbf{0.993} & \textbf{0.992} & 1.51 \\
\midrule
\multicolumn{10}{l}{\textit{Titan23}} \\
\midrule
KaHyPar   & 1.000 & 1.000 & 1.00
        & 1.000 & 1.000 & 1.00
        & 1.000 & 1.000 & 1.00 \\
hMETIS    & 0.987 & 1.072 & 0.23
        & 1.269 & 1.312 & 0.19
        & 1.118 & 1.132 & 0.15 \\
Mt-KaHyPar& 0.918 & 0.919 & 0.15
        & 1.037 & 1.023 & 0.12
        & 1.027 & 1.021 & 0.10 \\
PaToH     & 1.026 & 1.102 & \textbf{0.07}
        & 1.393 & 1.399 & \textbf{0.07}
        & 1.209 & 1.198 & \textbf{0.07} \\
K-SpecPart& \textbf{0.836} & \textbf{0.893} & 8.03
        & 1.090 & 1.104 & 4.45
        & 1.004 & 1.029 & 5.38 \\
\midrule
\rowcolor{ourscolor}
EvoPart   & 0.840 & 0.919 & 0.08
        & \textbf{0.936} & \textbf{0.987} & 0.32
        & \textbf{0.943} & \textbf{0.959} & 0.36 \\
\bottomrule
\end{tabular}
\end{table}

\section{Cost of the evolution run and further runs of the pipeline}
\label{app:replicates}

\begin{table}[h]
\caption{\revised{Cost of the evolution runs and quality of the selected programs. \emph{LoC} is the number of lines of code of the selected program. \emph{Tokens} are the input / output tokens of the $200$ LLM calls of a run (millions), \emph{Hours} the wall-clock time of the run. Cut is normalized to KaHyPar ($=1.00$) as in Tables~\ref{tab:main} and \ref{tab:titan}, pooled over $k\in\{2,3,4\}$; \emph{Time} is the wall time relative to KaHyPar over both suites.}}
\label{tab:replicates}
\centering
\small
\setlength{\tabcolsep}{4pt}
\renewcommand{\arraystretch}{1.2}
\setlength{\aboverulesep}{0pt}
\setlength{\belowrulesep}{0pt}
\begin{tabular}{l|c|cc|cc|cc|c}
\toprule
\multirow{2}{*}{\textbf{Run}} & \multirow{2}{*}{\textbf{LoC}} & \multicolumn{2}{c|}{\textbf{Cost}} & \multicolumn{2}{c|}{\textbf{ISPD98}} & \multicolumn{2}{c|}{\textbf{Titan23}} & \multirow{2}{*}{\textbf{Time}} \\
\cmidrule(lr){3-4}\cmidrule(lr){5-6}\cmidrule(lr){7-8}
 & & Tokens & Hours & Avg & Best & Avg & Best & \\
\midrule
\rowcolor{ourscolor}
R1-Paper & 1186 & 4.4 / 0.9 & 8.7 & \textbf{0.992} & \textbf{0.999} & \textbf{0.908} & \textbf{0.935} & 0.70 \\
\midrule
R2 & 1055 & 4.7 / 0.9 & 7.6 & 0.993 & 1.002 & 0.914 & 0.942 & \textbf{0.59} \\
R3 & 712  & 3.9 / 0.8 & 6.1 & 0.998 & 1.005 & 0.921 & 0.937 & 0.67 \\
\bottomrule
\end{tabular}
\end{table}

\revised{Table~\ref{tab:replicates} reports the cost of the evolution run behind EvoPart and of two further $200$-iteration runs of the same pipeline, together with the full-benchmark results of the program each run selected (same protocol as Tables~\ref{tab:main} and \ref{tab:titan}, geometric means over all $(\text{instance},k)$ cells of a suite). Every run starts from the same non-partitioning stub and uses the same models, score, population and evaluation grid. A run costs about $150$~USD at API prices and takes $6$--$9$ hours of wall time, including the evaluation of all candidates with four workers in parallel; its peak memory is about $5$~GB. This cost is paid once: EvoPart itself calls no LLM when it is used, and no further run is needed for the same problem. We release the harness for cases that go beyond it, for example a new objective such as the connectivity metric, new constraints, or an evolution that starts from the implementation of another hypergraph partitioner such as SIGHP~\citep{guan2026sighp}.}

\revised{The three runs give similar results. The average cut of the selected programs differs by at most 0.6\% on ISPD98 and 1.4\% on Titan23, all three are below KaHyPar on both suites, and their running time is 0.59–0.70× KaHyPar’s. Their scores under Equation~\ref{eq:score} on the training grid are all about 1.08. The runs settle on slightly different trade-offs among the three terms of the score: the program of R3 is 40\% shorter, that of R2 is the fastest, and that of the reported run has the lowest cut.}

\end{document}